\pdfoutput=1
\documentclass[sigconf, nonacm, pbalance]{acmart}

\usepackage{amsmath}
\usepackage{amsthm}
\usepackage{algorithm}
\usepackage{algpseudocode}
\usepackage{bm}
\usepackage{graphicx}
\usepackage{booktabs}
\usepackage{array}
\usepackage{multirow}
\usepackage{listings}
\usepackage{url}

\newtheorem{proposition}{Proposition}
\newcommand{\R}{\mathbb{R}}
\newcommand{\Rfinal}{R_{\mathrm{final}}}
\newcommand{\Rsoft}{R_{\mathrm{soft}}}
\newcommand{\Redge}{R_{\mathrm{edge}}}
\newcommand{\Rfoot}{R_{\mathrm{foot}}}

\newcommand{\Icard}{I_{\mathrm{card}}}
\newcommand{\Isym}{I_{\mathrm{sym}}}
\newcommand{\Iparse}{I_{\mathrm{parse}}}
\newcommand{\Ient}{I_{\mathrm{ent}}}
\newcommand{\Ijoin}{I_{\mathrm{join}}}
\newcommand{\Icart}{I_{\mathrm{cart}}}
\newcommand{\Isth}{I_{\mathrm{STH}}}
\newcommand{\Evalid}{E_{\mathrm{valid}}}
\newcommand{\pref}{\pi_{\mathrm{ref}}}
\newcommand{\ptheta}{\pi_{\theta}}
\newcommand{\sem}[1]{[\![#1]\!]}
\newcommand{\yes}{\checkmark}
\newcommand{\no}{$\times$}
\newcommand{\partly}{$\circ$}

\lstdefinestyle{sql}{
  language=SQL,
  basicstyle=\ttfamily\scriptsize,
  keywordstyle=\bfseries,
  columns=fullflexible,
  keepspaces=true,
  breaklines=true,
  showstringspaces=false,
  tabsize=2,
  numbers=none,
  deletekeywords={match},
  frame=single,
  framesep=2pt,
  xleftmargin=3pt,
  xrightmargin=3pt,
  aboveskip=2pt,
  belowskip=2pt,
  escapechar=@
}

\begin{document}

\title{Taming Topological Hallucinations in Text-to-SQL via Structural Risk Preference Optimization}

\author{Tianyu Cheng}
\affiliation{%
  \department{School of Computer Science}
  \institution{Northwestern Polytechnical University}
  \city{Xi'an}
  \country{China}
}
\email{ctyu@mail.nwpu.edu.cn}

\author{Qun Chen}
\affiliation{%
  \department{School of Computer Science}
  \institution{Northwestern Polytechnical University}
  \city{Xi'an}
  \country{China}
}
\email{chenbenben@nwpu.edu.cn}

\begin{abstract}

Even though large language models have significantly improved the accuracy of Text-to-SQL, complex real-world schemas still pose daunting challenges. Generated SQLs may contain topological hallucinations, e.g. fabricated schema entities and attributes, and disconnected join paths. The existing approaches that target these errors usually require the gold SQL of every training question, and may even need to execute candidate SQL queries for hallucination detection. Unfortunately, in real applications, frequently executing SQLs would undesirably consume a lot of computational resources, and it is usually inconvenient for users to provide gold SQLs for model training. To fill this void, this paper proposes RM-DPO (Risk-Margin DPO), a preference fine-tuning method that can effectively tame topological hallucinations without the need for gold SQLs or SQL execution. Specifically, RM-DPO scores sampled queries with an inherent schema risk, which can be computed based on the schema alone, and builds preference pairs between candidates for the same question, including minimally edited pairs that differ only in one topological hallucination, e.g. a single join. Each pair is then trained via a reference-free preference objective with a dynamically calibrated ratio margin that adapts to both the severity and certainty of structural hallucinations. We have empirically validated the efficacy of RM-DPO on the open benchmarks, BIRD, Spider and three Spider variants, based on various backbones. Our extensive experiments show that RM-DPO can effectively reduce structural hallucinations of the well fine-tuned Text2SQL models, thus improving their execution accuracy. It even outperforms the existing DPO approaches requiring gold SQLs.
\end{abstract}


\maketitle

\section{Introduction}
\label{sec:intro}

Text-to-SQL translates a natural-language question into an SQL query over a given database schema. Large language models (LLMs) have substantially raised the accuracy of this task~\cite{pourreza2023din,li2024codes,li2024dawn,luo2025nl2sql}, but complex schemas still pose challenges. In real-world scenarios, a model usually needs to choose among dozens of tables, keys and join paths, and it may refer to a table or column that does not exist, join two tables that the schema does not relate, or combine tables without any join condition. We call these errors \emph{topological hallucinations}. 

If we view the schema as a graph whose nodes are tables and columns and whose edges are the column pairs that can be joined, a topological hallucination refers to the phenomenon that a query uses a node or an edge, which does not exist in this graph. It is noteworthy that a query containing topological hallucinations may still be executable. For instance, joining \texttt{Player.player\_id} with \texttt{Match.match\_id} compares two integer IDs that the schema never relates, but the database can execute this query, whose results are meaningless. Unfortunately, even though topological hallucinations can be detected based on the schema alone, they are not rare events in Text2SQL translation. For instance, our experiments  (Section~\ref{sec:prelim}) show that on the development set of the popular BIRD benchmark, 24.2\% of the predictions of Qwen2.5-Coder-7B~\cite{hui2024qwen25coder} contain a severe topological error; 73.3\% of these predictions are wrong, and they account for a considerable portion (36.1\%) of its wrong predictions.

The existing remedies can be broadly categorized into three groups: 1) \emph{inference-time methods}, which require extra rounds of generation, e.g. multi-agent pipelines~\cite{wang2025macsql}, self-correction~\cite{pourreza2023din}, execution feedback~\cite{talaei2024chess} and multi-candidate selection~\cite{pourreza2025chase}. Some of them also execute candidate queries, which increases latency and raises concerns about load, permissions and data exposure as well; 2) \emph{Graph-based training methods}, which inject schema graph into an encoder through relation-aware attention or graph layers~\cite{wang2020rat,qi2022rasat,li2023graphix,liu2022issl,gong2024grl}; they change the model architecture, and need to be trained based on gold SQLs; 3) reinforcement learning (RL): it samples queries, uses a reward model to score them, and finally fine-tunes a Text2SQL model toward higher rewards, which usually correspond to more accurate semantic structures. 

\begin{figure*}[t]
\centering
\includegraphics[width=\textwidth]{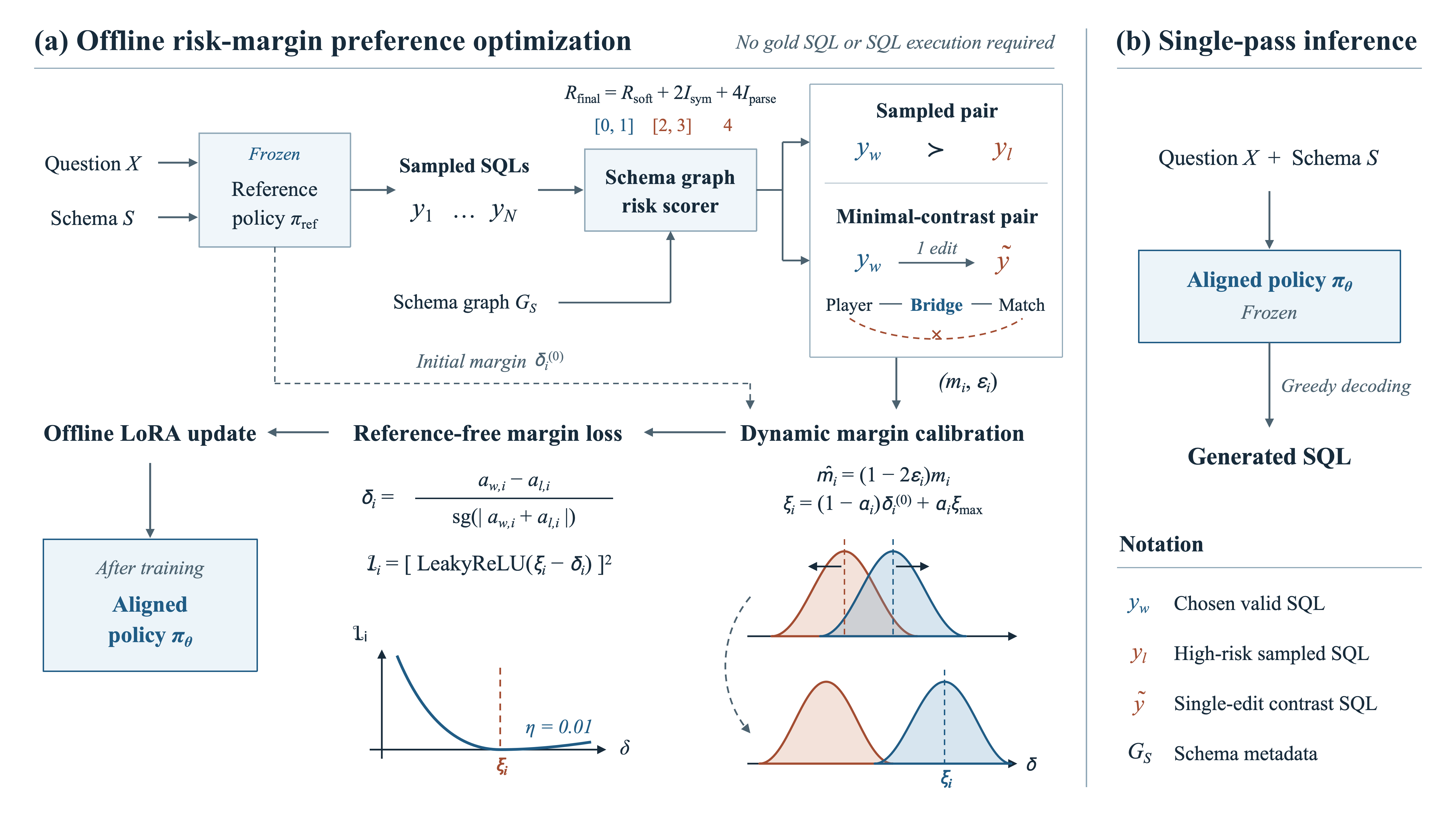}

\caption{Overview of RM-DPO. (1) Candidates are sampled from the starting model $\pref$. (2) Each candidate is scored by the schema-graph risk (hard checks, edge provenance, join multiplicity, footprint dispersion). (3) Sampled pairs and minimal-contrast pairs are built from the scores; each pair carries a severity $m$ and an automatic uncertainty $\varepsilon$, which calibrate a pair-specific ratio reward margin $\xi_i$. (4) The model is trained without a runtime reference model using the dynamic ratio-margin objective. At inference, the aligned model decodes once, greedily.}
\Description{Overview diagram of RM-DPO showing offline risk-margin preference optimization with candidate sampling, schema-graph risk scoring, sampled and minimal-contrast pair construction, dynamic margin calibration, reference-free margin loss, and single-pass greedy inference.}
\label{fig:pipeline}
\end{figure*}

It is noteworthy that since we focus on preference optimization, our proposal is orthogonal and supplemental to the 1st and 2nd categories of existing work. With regard to the RL-based approaches, the most challenging task is the design of reward model. Some of them~\cite{ma2026sqlr1,yao2025arctic,zhai2025excot,liu2025cotdpo} leverage execution rewards for this purpose, comparing the execution result of each sampled query with that of the gold query on a given database. Others take advantage of structural rewards; for instance, graph-reward-SQL~\cite{weng2025graphreward} matches the relational operator tree of a candidate against that of the gold query, and reasoning-SQL~\cite{pourreza2025reasoning} rewards the overlap between their schema items. Unfortunately, the reward designs in the existing RL-based approaches have two limitations. Firstly, they require either gold SQLs or SQL execution, even both. In real applications, frequent SQL executions would undesirably tie up a lot of computational resources, meanwhile it is usually inconvenient for users to provide training data with gold labels. Secondly, most of them reward similarity to a gold query, but not structural validity, which is key to the detection of topological hallucination. Due to the limited number of training data with gold SQLs, a trained model may often hallucinate about structural patterns that do not happen in the training data. As shown in Fig.~\ref{fig:example}(a) (Section~\ref{sec:prelim}), the hallucinated query uses five of the six tables of the correct query, but follows an invalid join path. It receives a high structural reward, whereas a correct query that follows a different but valid join path may receive a lower one.

To address these two limitations, we propose RM-DPO (Risk-Margin DPO), which can optimize a Text2SQL model towards less topological hallucinations without the need for gold SQL or SQL execution. Our proposal is motivated by the observation on the model's own samples. When a Text2SQL model samples several queries for the same question, it often produces both schema-consistent queries and hallucinated ones: on the BIRD training split, 71.3\% of the questions with at least one topology-violating sample also have a violation-free sample. In other words, the model can often write the semantically correct structure but may not be able to rank it first. This makes preference learning~\cite{rafailov2023dpo} a natural fit, because it reorders the model's own candidates instead of teaching new content.

The key idea of RM-DPO is to judge each candidate against the schema rather than against a gold query. To this end, we define a measure of \emph{structural risk} that combines hard checks for the forms of topological hallucination with three kinds of graded evidence. The part of \emph{hard risk} consists of deterministic checks for the four forms of topological hallucination: a nonexistent table or column, a join that the schema does not support, a disconnected join graph, and a query that cannot be parsed. A query that fails any of these checks relies on relationships that the schema does not state, so its answer is very probably wrong, whatever the question asks. The part of \emph{soft risk} grades a query by three types of evidence: how well each join edge is supported by the schema (e.g., by a declared foreign key or only by matching column names), whether a join duplicates rows before an aggregate, and how much the model's candidates disagree on which tables to connect. We prioritize hard risk over soft risk so that a query with a hard violation always has a higher risk than another query without any. Because the measurement of structural risk does not depend on any reference query, it accepts every valid alternative query.

We have sketched the pipeline of the proposed RM-DPO in Fig.~\ref{fig:pipeline}, which consists of the following three steps: 

\begin{enumerate}
\item \textbf{Construction of Preference Pairs:} for each training question, RM-DPO samples several candidates from the baseline model and scores them by the structural risk. All preference pairs are constructed between two candidates for the same question. Specifically, RM-DPO constructs two types of pairs: 1) \emph{sampled pairs}, where it selects the generated sample with the lowest risk as the preferred query, while considering the highest-risk candidate as the rejected query; 2)  \emph{artificially constructed pairs}, which are constructed by editing a preferred query in exactly one of five hallucination-generation operators, e.g., by replacing the path through the bridge table \texttt{Match\_Player} with the direct join of \texttt{Player} and \texttt{Match} in Fig.~\ref{fig:example}(a). The two queries of an artificially constructed pair are identical except for one structural manipulation, so the pair teaches the model to avoid that structural hallucination without favoring any other part of the query.

\item \textbf{Determination of Risk Margins:} each constructed preference pair is assigned a severity margin $m$ (the structural risk gap between its two queries) and an automatic uncertainty estimate $\varepsilon\in[0,1/2]$ derived solely from deterministic schema checks or candidate consensus (without gold SQL, execution, or manual auditing). Combining both yields a certainty-calibrated risk margin $\tilde{m}=(1-2\varepsilon)m$ that governs a pair-specific target ratio margin $\xi_i\in[-1,1]$, smoothly interpolating between the starting model's initial ratio gap $\delta_i^{(0)}$ and a global quantile ceiling $\xi_{\max}$: severe, reliable errors push $\xi_i$ close to $\xi_{\max}$, whereas ambiguous near-tie pairs keep $\xi_i$ anchored near $\delta_i^{(0)}$.

\item \textbf{Risk-aware Fine-tuning:} RM-DPO optimizes the pairs offline with a reference-free preference objective $[\mathrm{LeakyReLU}(\xi_i-\delta_i)]^2$ over the scale-invariant ratio reward gap $\delta_i\in[-1,1]$. By normalizing the length-averaged log-probability difference with its stop-gradient magnitude, the objective eliminates both the DPO temperature $\beta$ and any runtime reference model $\pref$. Severe structural violations ($\tilde{m}$ large) are decisively separated toward $\xi_{\max}$ even when initially misranked ($\delta_i^{(0)}<0$), while ambiguous near-tie pairs ($\tilde{m}\to 0$) induce vanishing loss and gradient around $\delta_i^{(0)}$---preserving the starting model's semantic ranking without requiring a pair-filtering threshold $\gamma$---and already-separated tail pairs ($\delta_i>\xi_i$) are protected from backward pull by the small negative slope of $\mathrm{LeakyReLU}$. At inference time, the aligned model decodes once, greedily.

\end{enumerate}

Our contributions are as follows:
\begin{itemize}
\item \textbf{Problem analysis.} We show that topological hallucination is a frequent cause of wrong answers and is largely a ranking failure: the model often samples a schema-consistent query but does not rank it first.
\item \textbf{Method.} We propose RM-DPO, which scores candidates with a schema-graph risk computed from the schema alone, applies the risk only within each question through sampled and minimal-contrast pairs, and trains these pairs with a reference-free, dynamically calibrated ratio-margin objective (Section~\ref{sec:method}).
\item \textbf{Evaluation.} On five benchmarks and six backbones, RM-DPO, without gold SQL or execution, outperforms graph-based training methods on their own backbones and, on the same base model, RL with gold-matching structural rewards, DPO with gold SQL and supervised fine-tuning on gold SQL. Most of the questions it corrects had a structural error before. We further verify each component via ablation and sensitivity studies, and show that offline reference-free training reduces GPU cost by 3--5$\times$ compared with online GRPO (Section~\ref{sec:exp}).
\end{itemize}

\section{Related Work}
\label{sec:related}

\textbf{LLM-based Text-to-SQL.} Benchmarks have moved from the cross-domain Spider~\cite{yu2018spider} to the larger and noisier databases of BIRD~\cite{li2023bird}. Many recent gains come from additional computation around a frozen LLM: decomposition and self-correction~\cite{pourreza2023din}, multi-agent collaboration~\cite{wang2025macsql}, pipelines that combine schema filtering, multi-path generation, execution feedback and candidate selection~\cite{talaei2024chess,pourreza2025chase}, and retrieval of demonstrations by logical operator composition~\cite{ren2024purple} or by schema-link graphs~\cite{lee2025dcg}. The data management community has studied how ready such systems are for deployment~\cite{li2024dawn,luo2025nl2sql} and has built open models specialized for the task~\cite{li2024codes,li2025omnisql}. Another line moves computation to training time through supervised fine-tuning~\cite{li2025omnisql} or preference optimization driven by execution outcomes~\cite{zhai2025excot,liu2025cotdpo}.

\textbf{Reinforcement learning for Text-to-SQL.} Online RL with group relative policy optimization (GRPO)~\cite{shao2024deepseekmath} has become the dominant training-time approach. SQL-R1~\cite{ma2026sqlr1} and Arctic-Text2SQL-R1~\cite{yao2025arctic} reward execution correctness; Arctic finds that this simple reward, with a small credit for executable queries, is competitive with richer reward designs. Reasoning-SQL~\cite{pourreza2025reasoning} adds partial rewards for schema-linking overlap, n-gram overlap and syntax validity, together with an LLM judge, all computed against the gold query. Reward-SQL~\cite{zhang2025rewardsql} supervises intermediate reasoning steps with a process reward model. Graph-Reward-SQL~\cite{weng2025graphreward} avoids execution by matching the relational operator tree of a candidate with that of the gold query, both for the whole query and for each CTE step. PPOCoder~\cite{shojaee2023ppocoder} uses syntax-tree and data-flow matching against reference code for general code generation, and RuCo-C~\cite{wang2025ruco} replaces query-level comparison with automatically generated, question-specific rubrics and critiques. The structural rewards in this line measure similarity to a reference query. In contrast, RM-DPO measures validity against the schema, needs neither gold SQL nor execution, and uses the signal to compare candidates of the same question rather than as a reward to maximize online (Section~\ref{sec:pairs}).

\textbf{Schema grounding and validation.} Graph-based training methods inject relational inductive bias through relation-aware attention~\cite{wang2020rat,qi2022rasat}, graph-aware layers~\cite{li2023graphix}, iteratively learned schema-linking graphs~\cite{liu2022issl} or explicit graph reasoning~\cite{gong2024grl}; all of them are trained on gold SQL. DB-Explore~\cite{ma2025dbexplore} instead explores database graphs with a teacher LLM to generate fine-tuning data. Alignment-based prompting grounds the question against the schema before generation~\cite{qu2024before}, and long schema prompts are known to degrade with context length~\cite{liu2024lost}. Constrained decoding rejects tokens that cannot lead to a parseable, schema-consistent query~\cite{scholak2021picard,ugare2024syncode}, but it guarantees only local well-formedness. REDSQL~\cite{ren2025redsql} checks constraints on the input relations of query operations against the full database content at inference time and asks an LLM to refine the query. RM-DPO instead uses schema-level structure at training time, reads no database content and adds no inference step, so it is complementary to such validators. For evaluation, test-suite accuracy~\cite{zhong2020testsuite} compares results on distilled sets of database instances to approximate semantic correctness.

\textbf{Preference optimization with graded preferences.} DPO~\cite{rafailov2023dpo} replaces reward modeling and RL with a closed-form objective over pairwise preferences, and it treats all pairs alike. ODPO~\cite{amini2024odpo} adds a per-pair offset that grows with the score difference between the two responses; $\alpha$-DPO~\cite{wu2024alphadpo} and $\gamma$-PO~\cite{sun2025gammapo} calibrate margins adaptively; SimPO~\cite{meng2024simpo} uses a length-normalized, reference-free reward; and robust DPO~\cite{chowdhury2024rdpo} corrects for preference labels that are flipped at random. These methods derive the strength of a preference from a reward model, human ratings or the policy itself. In structured domains, preferences are usually labeled automatically, for example from rollout correctness in mathematics~\cite{wang2024mathshepherd}. Closest to our construction, MBR-DPO~\cite{yang2024mbrdpo} ranks samples by a consensus utility to form pairs. Our footprint dispersion is also consensus-based, but the hard checks, edge provenance and join multiplicity are not. In RM-DPO, the strength of a preference and its uncertainty come from schema evidence that can be checked deterministically, and minimal-contrast pairs restrict each preference to a single structural decision. Moreover, RM-DPO adopts a reference-free, scale-invariant ratio-reward formulation with a LeakyReLU margin loss---eliminating both the temperature hyperparameter $\beta$ and a runtime reference model---and generalizes its global quantile boundary into a pair-specific dynamic margin $\xi_i$ anchored to each pair's initial gap and calibrated by schema-derived severity and certainty.

\textbf{Summary.} Table~\ref{tab:design} compares the main approaches by what they require. RM-DPO is the only approach that satisfies all seven properties, combining schema-only graded supervision with fully offline preference optimization.

\begin{table}[t]
\centering
\caption{Approaches for reducing topological hallucinations. Single pass: one decoding pass at inference. No gold / No exec.: training uses no gold SQL / executes no candidate query. As is: architecture and decoder unchanged. Many ans.: valid alternative queries are not penalized. Graded: the signal distinguishes how severe an error is. Offline: no sampling loop during training. \yes: yes; \partly: partly; \no: no.}
\label{tab:design}
\setlength{\tabcolsep}{2pt}
\footnotesize
\begin{tabular}{lccccccc}
\toprule
Approach & \shortstack{Single\\pass} & \shortstack{No\\gold} & \shortstack{No\\exec.} & \shortstack{As\\is} & \shortstack{Many\\ans.} & \shortstack{Gra-\\ded} & \shortstack{Off-\\line}\\
\midrule
Inference-time loops & \no & \yes & \partly & \yes & \yes & \no & \yes\\
Graph-based encoders & \yes & \no & \yes & \no & \partly & \no & \yes\\
Constrained decoding & \partly & \yes & \yes & \no & \yes & \no & \yes\\
SFT on gold SQL & \yes & \no & \yes & \yes & \no & \no & \yes\\
\midrule
RL: execution reward & \yes & \no & \no & \yes & \yes & \partly & \no\\
RL: gold-matching reward & \yes & \no & \partly & \yes & \partly & \yes & \no\\
RM-DPO (ours) & \yes & \yes & \yes & \yes & \yes & \yes & \yes\\
\bottomrule
\end{tabular}
\end{table}

\section{Preliminaries}
\label{sec:prelim}

Provided with a dataset schema and a set of training questions, together with a backbone model, $\pref$, the goal is to fine-tune $\pref$ by preference optimization such that it can answer questions with fewer topologically hallucinated queries. In this paper, we suppose that preference optimization should be conducted without referring to gold SQL or execution. 

As usual, suppose that a schema $S$ consists of tables, their columns, key constraints and foreign keys. For a query $y$, let $\sem{y}_D$ denote its result on a database instance, $D$. Formally, we view $S$ as a graph $G_S=(V_S,\Evalid)$: its nodes $V_S$ are the tables and columns of $S$, and its edges $\Evalid$ are the column pairs that may be joined. After parsing and normalization, a query $y$ consists of a set of query blocks $\mathcal{B}(y)$, i.e., the main query and its subqueries. Each block $b$ has base tables $V_b$ and join predicates $J_b$, which form a join graph $G_b=(V_b,J_b)$. We write $\hat V(y)$ for the schema entities and $J(y)$ for the join predicates of the whole query.

\vspace{0.05in}
\noindent\textbf{Topological Hallucinations:}
we consider four general forms of topological hallucination, each of which can be detected by an indicator as follows:
\begin{align}
\Ient(y,S)&=\mathbf{1}\big[\exists v\in\hat V(y):\ v\notin V_S\big], \label{eq:ient}\\
\Ijoin(y,S)&=\mathbf{1}\big[\exists e\in J(y):\ e\notin\Evalid\big], \label{eq:ijoin}\\
\Icart(y,S)&=\mathbf{1}\big[\exists b\in\mathcal{B}(y):\ |V_b|>1 \wedge G_b \text{ disconnected}\big], \label{eq:icart} \\
\Iparse(y)&=\mathbf{1}\big[\mathrm{parse}(y)=0\big]
\end{align}
in which $\mathrm{parse}(y)=0$ indicates that parsing or normalization fails. Note that $\Ient$ flags nonexistent tables or columns, $\Ijoin$ flags joins that the schema does not support, and $\Icart$ flags query blocks containing tables being not connected by joins, in which case the block degenerates into a Cartesian product. If parsing fails, no join graph can be extracted. 

It is worth pointing out that our definition of topological hallucinations compares a SQL query against the database schema, rather than against its question. They are general measures applicable across real-world databases, and can also be easily quantified. Specifically, a generated SQL is flagged as a \emph{severe topological hallucination} if
\begin{equation}
\Isth(\hat y,S)=\max\{\Ient,\Ijoin,\Icart,\Iparse\}=1, 
\end{equation}
or it fails any of the hallucination checks. Accordingly, the \emph{severe topological hallucination rate} (STHR) is defined as the percentage of predictions in an evaluation set with $\Isth=1$.

Our experiments show that the existing LLMs, especially open-sourced ones, still struggle to contain topological hallucinations. As shown in Table~\ref{tab:errors}, for Qwen2.5-Coder-7B on the BIRD development set, severe topological hallucination is a major source of prediction errors: 36.1\% of the wrong predictions contain at least one.

Consider the question \emph{``For draw matches in the 2015 season held in London, list the home-team players who appeared in the match and the name of their team''} over the tables \texttt{Player}, \texttt{Team}, \texttt{Season}, \texttt{Venue}, \texttt{Match} and the bridge table \texttt{Match\_Player}(\texttt{match\_id}, \texttt{player\_id}, \texttt{team\_id}, \texttt{side}). In this schema, players can be reached from a match only through \texttt{Match\_Player}. The query in Fig.~\ref{fig:example}(a) has all filters right but joins \texttt{Player.player\_id} directly to \texttt{Match.match\_id}; the query in Fig.~\ref{fig:example}(b) follows the bridge path. Both queries parse and execute, but only the second one returns an answer that the schema determines.

\begin{table}[t]
\centering
\caption{Predictions of Qwen2.5-Coder-7B on the BIRD development set (1,534 questions), split by execution correctness and severe topological violation.}
\label{tab:errors}
\setlength{\tabcolsep}{6pt}
\footnotesize
\begin{tabular}{lrrr}
\toprule
& Exec.-correct & Exec.-wrong & Total\\
\midrule
Violation-free & 682 & 481 & 1,163\\
Severe violation & 99 & 272 & 371\\
\midrule
Total & 781 & 753 & 1,534\\
\bottomrule
\end{tabular}
\end{table}

\begin{figure}[t]
\centering
\footnotesize (a) Unsupported shortcut join
\begin{lstlisting}[style=sql]
SELECT DISTINCT P.player_name, T.team_name
FROM Player P
JOIN Match M ON P.player_id = M.match_id  -- no edge
JOIN Team T ON T.team_id = M.home_team_id
JOIN Season S ON S.season_id = M.season_id
JOIN Venue V ON V.venue_id = M.venue_id
WHERE S.season_name = '2015' AND V.city = 'London'
  AND M.home_score = M.away_score;
\end{lstlisting}
\vspace{2pt}
(b) Schema-supported bridge path
\begin{lstlisting}[style=sql]
SELECT DISTINCT P.player_name, T.team_name
FROM Match M
JOIN Season S ON S.season_id = M.season_id
JOIN Venue V ON V.venue_id = M.venue_id
JOIN Match_Player MP ON MP.match_id = M.match_id
                    AND MP.side = 'home'
JOIN Player P ON P.player_id = MP.player_id
JOIN Team T ON T.team_id = MP.team_id
           AND T.team_id = M.home_team_id
WHERE S.season_name = '2015' AND V.city = 'London'
  AND M.home_score = M.away_score;
\end{lstlisting}
\caption{Running example. Query (a) runs because both IDs are integers, but its join has no edge in the schema graph. Query (b) reaches players through the bridge table \texttt{Match\_Player}.}
\Description{Side-by-side SQL queries illustrating an unsupported direct join between Player and Match versus a valid join path through the Match\_Player bridge table.}
\label{fig:example}
\end{figure}

\section{Methodology}
\label{sec:method}

Fig.~\ref{fig:pipeline} shows the framework of RM-DPO. Its input is a set of training questions with their schemas, but without gold SQL, together with a starting backbone $\pref$; its output is a fine-tuned model of $\ptheta$. RM-DPO consists of three modules:
\begin{enumerate}
\item \textbf{Preference Pair Construction} (Section~\ref{sec:pairs}): RM-DPO builds two types of preference pairs for each question: 1) sampled pairs, which are samples from $\pref$ for each training question; 2) edited pairs, obtained by injecting a single structural error into a safe candidate.
\item \textbf{Structural Risk Estimation} (Section~\ref{sec:risk}): it estimates structural risk for each constructed preference pair, which consists of a measure of hard risk and a measure of soft risk.
\item \textbf{Risk-aware preference optimization} (Section~\ref{sec:objective}): it maps each pair's risk margin, automatic uncertainty, and initial policy gap to a dynamic ratio target margin $\xi_i$, and trains $\ptheta$ without a runtime reference model using a scale-invariant LeakyReLU margin objective.
\end{enumerate}

Algorithm~\ref{alg:rmdpo} summarizes the procedure. In the rest of this section, we detail technical solutions for the three modules. 

\subsection{Preference Pair Construction}
\label{sec:pairs}

Since RM-DPO aims to tame topological hallucinations rather than to semantically align with questions, it compares candidates of the same question. We construct two types of pairs: sampled pairs, selected from the model's own candidates, and edited pairs, generated by injecting a single structural hallucination into a safe candidate.

\vspace{0.05in}
\noindent\textbf{Sampled Pairs:} let $x=\mathrm{Serialize}(X,S)$ be the model input, which contains the question $X$ and the schema $S$. For each training question, we sample $N$ candidates at temperature $T$:
\begin{equation}
\mathcal{Y}=\{y_1,\dots,y_N\}\sim\pref(\cdot\mid x;T).
\end{equation}

Based on the generated candidates, RM-DPO selects the lowest-risk candidate without any hard violation as the chosen query, $y_w$, as follows:
\begin{align}
\mathcal{Y}^{+}&=\{y\in\mathcal{Y}:\Isym(y)=0\wedge\Iparse(y)=0\},\\
y_w&=\arg\min\nolimits_{y\in\mathcal{Y}^{+}}\Rfinal(y),
\end{align}
and it selects the highest-risk candidate whose risk strictly exceeds that of $y_w$ as the rejected query $y_l$:
\begin{align}
\mathcal{Y}^{-}&=\{y\in\mathcal{Y}\setminus\{y_w\}:\Rfinal(y)>\Rfinal(y_w)\},\\
y_l&=\arg\max\nolimits_{y\in\mathcal{Y}^{-}}\Rfinal(y).
\end{align}
A question yields no sampled pair if $\mathcal{Y}^{+}$ or $\mathcal{Y}^{-}$ is empty. Notably, RM-DPO requires no pair-filtering threshold during pair construction: because our dynamic ratio-margin objective (Section~\ref{sec:objective}) sets each pair's target boundary to $\xi_i=(1-\alpha_i)\delta_i^{(0)}+\alpha_i\xi_{\max}$ with $\alpha_i=1-e^{-\tilde{m}_i}$ and $\tilde{m}_i=(1-2\varepsilon_i)m_i$, as $m_i\to 0$ we have $\alpha_i\to 0$ and $\xi_i\to\delta_i^{(0)}$, so both the initial loss and gradient vanish smoothly---preserving the starting policy's preference even when $\delta_i^{(0)}<0$ and naturally suppressing noisy near-tie soft-risk pairs without an external threshold.

\vspace{0.05in}
\noindent\textbf{Edited Pairs:} sampled pairs may not generate sufficient structural hallucinations that need to be addressed. On the other hand, the two queries of a sampled pair often differ in several places, so the model cannot precisely identify the preference that should be referred to. To generate targeted hallucination signals, RM-DPO also edits a chosen query $y_w$ in exactly one place with one of the five operators as shown in Table~\ref{tab:operators}, each of which injects one type of structural hallucination. For example, applying M1 to query (b) in Fig.~\ref{fig:example} replaces the path through the bridge table \texttt{Match\_Player} by a direct join between \texttt{Player} and \texttt{Match}, as in query (a).

\begin{table}[t]
\centering
\caption{Edit operators for constructing edited pairs.}
\label{tab:operators}
\setlength{\tabcolsep}{3pt}
\footnotesize
\begin{tabular}{>{\raggedright\arraybackslash}p{0.19\columnwidth}>{\raggedright\arraybackslash}p{0.56\columnwidth}l}
\toprule
Operator & Edit applied to $y_w$ & Triggers\\
\midrule
M1 bridge shortcut & replace a path $A$--bridge--$B$, whose bridge columns are otherwise unused, by a direct equality between type-compatible key columns of $A$ and $B$ that is not in $\Evalid$ & $\Ijoin$\\
M2 wrong key & replace one column of a valid join by another column of the same table and type, so that the edge is no longer in $\Evalid$ & $\Ijoin$\\
M3 dropped join & delete a join predicate whose removal disconnects $G_b$ & $\Icart$\\
M4 fan-out & before an aggregate over $t$, join an unused table that references $t$ through a foreign key & $\Icard$ only\\
M5 borrowed column & qualify a column with a table that does not contain it & $\Ient$\\
\bottomrule
\end{tabular}
\end{table}

In the construction, edited pairs are mixed with sampled pairs at ratio $\rho$. Because $y_w$ and $\tilde y$ share identical phrasing everywhere outside the single edited structural locus, each edited pair isolates the injected topological hallucination from unrelated syntactic or semantic differences.

\subsection{Structural Risk Estimation}
\label{sec:risk}

Without gold SQL or execution, the only reference for judging a candidate query is the schema. We therefore score each candidate by how well its structure is supported by the schema. The resulting structural risk combines a hard risk, which flags the four topological hallucinations of Section~\ref{sec:prelim}, and a soft risk, which grades the candidates that pass these checks.

\textbf{Candidate sampling and parsing.}
\label{sec:sampling}
Let $x=\mathrm{Serialize}(X,S)$ be the model input, which contains the question $X$ and the schema $S$. For each training question, we sample $N$ candidates at temperature $T$:
\begin{equation}
\mathcal{Y}=\{y_1,\dots,y_N\}\sim\pref(\cdot\mid x;T).
\end{equation}
We parse each candidate with sqlglot, resolve aliases, expand common table expressions and qualify every column with its table. We then split the query into blocks (the main query and its subqueries) and collect the join predicates of each block from \texttt{JOIN}~\dots~\texttt{ON} clauses, cross-table equalities in \texttt{WHERE} and correlated predicates. Each predicate is stored as an unordered pair of columns.

\subsubsection{Valid join edges}
Both the hard and the soft risk rely on knowing which column pairs the schema allows to be joined. Once per database, we record for each column $c$ its type, its table $\mathrm{tab}(c)$ and whether it is unique: $u(c)=1$ if $c$ is a single-column primary key or has a single-column \texttt{UNIQUE} constraint. Two columns are \emph{name-related} if their names are equal, or if the name of one equals the table name of the other followed by \texttt{\_id} or \texttt{id}. A join edge $e=(c_1,c_2)$ is assigned to the first of the following tiers that it satisfies, ordered from the strongest to the weakest evidence:
\begin{itemize}
\item $E_{\mathrm{decl}}$: a foreign key declared in the database definition;
\item $E_{\mathrm{meta}}$: a foreign key listed in the schema files of the benchmark but missing from the database definition;
\item $E_{\mathrm{intro}}$: name-related columns of the same type, one of which is the primary key of its table;
\item $E_{\mathrm{compat}}$: name-related columns of the same type, one of which is unique.
\end{itemize}
The set of valid edges $\Evalid$ is the union of the four tiers. All tiers use only names and declared constraints, and none of them reads table contents. Name-relatedness is required for the two inferred tiers; otherwise any two integer keys would form a valid edge, and the shortcut join \texttt{Player.player\_id = Match.match\_id} in Fig.~\ref{fig:example}(a) would be accepted.

\subsubsection{Hard risk}
The hard risk uses the indicators $\Ient$, $\Ijoin$, $\Icart$ and $\Iparse$ defined in Section~\ref{sec:prelim}. We merge the first three into one indicator of a topological violation,
\[\Isym=\max\{\Ient,\Ijoin,\Icart\},\]
and keep $\Iparse$ separate, because a query that cannot be parsed has no structure that could be checked. In the running example, query (a) has $\Ijoin=1$, since its join between \texttt{Player.player\_id} and \texttt{Match.match\_id} is not in $\Evalid$, whereas query (b) passes all hard checks.

\subsubsection{Soft risk}
Candidates that pass the hard checks can still differ in how reliable their structure is. We grade them by three soft terms.

\emph{Edge provenance.} A join along a declared foreign key is more reliable than a join inferred from column names. We assign each valid edge a fixed provenance risk $p(e)$ according to its evidence tier---$0$, $0.2$, $0.4$, and $0.6$ for $E_{\mathrm{decl}}$, $E_{\mathrm{meta}}$, $E_{\mathrm{intro}}$, and $E_{\mathrm{compat}}$, respectively---and combine the edges of a query by a noisy-OR:
\begin{equation}
\Redge(y)=1-\!\!\prod_{e\in J(y)\cap\Evalid}\!\!\big(1-p(e)\big).
\label{eq:redge}
\end{equation}
A query without joins has $\Redge=0$. We use a noisy-OR rather than an average because one weak edge is enough to make a join path unreliable, and an average would dilute it in a long join chain.

\emph{Join multiplicity.} Joining a table to the many side of a one-to-many relationship duplicates its rows, and an aggregate over the duplicated rows returns a wrong value. For a join predicate $t_1.c_1=t_2.c_2$, a row of $t_1$ can match several rows of $t_2$ unless $c_2$ is unique; we call the step $t_1\!\to\!t_2$ \emph{duplicating} if $u(c_2)=0$. In a block $b$, we set $\mathrm{dup}_b(t)=1$ if some step is duplicating when the predicates of $b$ are oriented away from table $t$ along the shortest paths of $G_b$. We then set $\Icard(y)=1$ if some block $b$ contains an aggregate $f(t.c)$ with $f\in\{\textsc{sum},\textsc{avg},\textsc{count}(c)\}$ and without \textsc{distinct}, such that $\mathrm{dup}_b(t)=1$ and the \textsc{group by} clause of $b$ contains no unique column of a table reached by a duplicating step. This rule covers both the fan trap, where $t$ is joined directly to a many side, and the chasm trap, where $t$ reaches a many side through an intermediate one side. We exclude \textsc{count}(*), whose intended unit of counting is ambiguous, and treat $\Icard$ as a soft term because some duplicating aggregations are intended.

\emph{Footprint dispersion.} When the candidates of a question disagree on which tables and joins to use, the join path of any single candidate is more likely to be a guess. We define the \emph{footprint} $F(y)=(T(y),C(y),E(y))$ of a query as its tables, qualified columns and join edges. Let $P$ index the parseable candidates and let $\mathrm{Jac}(\emptyset,\emptyset)=1$. The dispersion of candidate $y_i$ is its average footprint distance to the other candidates:
\begin{align}
d(y_i,y_j)&=1-\tfrac{1}{3}\textstyle\sum_{Z\in\{T,C,E\}}\mathrm{Jac}(Z_i,Z_j),\\
\Rfoot(y_i)&=\frac{1}{|P|-1}\sum_{j\in P,\,j\neq i} d(y_i,y_j),
\end{align}
with $\Rfoot=0$ when $|P|\le 1$. Unlike the tree edit distance between syntax trees~\cite{zhang1989ted}, $d$ ignores expressions, functions and literals, so it compares \emph{what} the candidates connect rather than \emph{how} they are written.

\subsubsection{Combining hard and soft risk}
\label{sec:combination}
We average the three soft terms and add the hard indicators with fixed lexicographic offsets:
\begin{align}
\Rsoft(y)&=\tfrac{1}{3}\big[\Redge(y)+\Icard(y)+\Rfoot(y)\big],\\
\Rfinal(y)&=\Rsoft(y)+2\Isym(y)+4\Iparse(y).
\label{eq:rfinal}
\end{align}
Since $\Rsoft\in[0,1]$, these fixed structural offsets place violation-free candidates in $[0,1]$, topological violations in $[2,3]$, and parse failures at $4$ without introducing tunable hyperparameters. Thus a candidate with a more severe type of error always has a higher risk than any candidate with a less severe one, whatever their soft terms are. In the running example, query (a) receives a risk of at least 2, whereas query (b) receives a risk of at most 1. The soft terms are used only in training; the evaluation metric STHR uses the hard indicators only.

\subsection{Risk-aware Preference Optimization}
\label{sec:objective}

Standard DPO~\cite{rafailov2023dpo} keeps a frozen reference model $\pref$ in memory throughout training, relies on a sensitive scaling temperature $\beta$, and applies the same unbounded logistic objective to every pair. In our schema-risk setting, however, preference pairs exhibit sharply asymmetric directional reliability. A pair with a large risk margin $m_i=\Rfinal(y_l)-\Rfinal(y_w)$---such as an edited pair or a severe topological violation ($\Isym=1$ or $\Iparse=1$)---almost certainly points in the right structural direction and should be separated decisively, even if the starting checkpoint initially ranks $y_l$ ahead of $y_w$. Conversely, a near-tie soft-risk pair ($m_i\to 0$) compares two structurally valid queries whose relative semantic correctness is uncertain; forcing a large separation on such a pair risks overturning a semantically superior query.

\textbf{Reference-free ratio reward gap.} To eliminate both the temperature $\beta$ and runtime dependence on $\pref$, we adopt a bounded ratio-reward representation over length-normalized log-probabilities.
For a pair $i=(x,y_w,y_l)$, let
\begin{equation}
a_{w,i}=\frac{1}{|y_w|}\log\ptheta(y_w\mid x),\qquad a_{l,i}=\frac{1}{|y_l|}\log\ptheta(y_l\mid x)
\label{eq:avglogp}
\end{equation}
denote the length-averaged log-probabilities under the current policy $\ptheta$, and define the \emph{ratio reward gap}
\begin{equation}
\delta_i=\frac{a_{w,i}-a_{l,i}}{\mathrm{sg}\big(|a_{w,i}+a_{l,i}|\big)}\in[-1,1],
\label{eq:ratio}
\end{equation}
where $\mathrm{sg}(\cdot)$ is the stop-gradient operator. Under any softmax policy, $a_{w,i},a_{l,i}<0$ and $s_i=\mathrm{sg}(|a_{w,i}+a_{l,i}|)=-(a_{w,i}+a_{l,i})>0$. Normalizing by $s_i$ cancels any multiplicative scaling factor $\beta>0$ identically, removes $\pref$ from optimization, bounds $\delta_i$ within $[-1,1]$, and---thanks to $\mathrm{sg}(\cdot)$---preserves both pairwise ordering ($\mathrm{sign}(\delta_i)=\mathrm{sign}(a_{w,i}-a_{l,i})$) and gradient direction ($\nabla_\theta\delta_i=s_i^{-1}\nabla_\theta(a_{w,i}-a_{l,i})$).

\textbf{Risk-calibrated dynamic margin and objective.} Before training, we evaluate the starting checkpoint $\pref$ once offline on $\mathcal{D}$ to obtain the initial ratio gaps $\{\delta_j^{(0)}\}_{j=1}^{|\mathcal{D}|}$ and anchor a global upper target to their $t$-th empirical quantile (fixing $t=0.95$ for verifiable structural supervision):
\begin{equation}
\xi_{\max}=Q_t\!\big(\{\delta_j^{(0)}\}_{j=1}^{|\mathcal{D}|}\big).
\label{eq:ximax}
\end{equation}
Applying a static target $\xi_{\max}$ uniformly across $\mathcal{D}$ would push ambiguous soft-risk pairs as hard as severe violations, while simply scaling $\xi_{\max}$ to a non-negative fraction still fails on initially misranked near-tie pairs ($\delta_i^{(0)}<0$, $m_i\to 0$), where pushing toward $0$ still applies a large gradient of magnitude $2|\delta_i^{(0)}|$ and risks flipping a semantically valid ranking. Instead, without introducing any outer sample-weight multiplier or extra hyperparameter, RM-DPO computes each pair's certainty-calibrated risk margin $\tilde{m}_i=(1-2\varepsilon_i)\,m_i$ (where $\varepsilon_i\in[0,1/2]$ is the automatic judgment uncertainty) and defines a pair-specific dynamic target margin $\xi_i\in[-1,1]$ by interpolating between $\delta_i^{(0)}$ and $\xi_{\max}$:
\begin{align}
\tilde{m}_i&=(1-2\varepsilon_i)\,m_i,\qquad \alpha_i=1-e^{-\tilde{m}_i}\in[0,1),\label{eq:alpha}\\
\xi_i&=(1-\alpha_i)\,\delta_i^{(0)}+\alpha_i\,\xi_{\max}.\label{eq:xii}
\end{align}
The exponential correction strength $\alpha_i=1-e^{-\tilde{m}_i}$ aligns naturally with our fixed lexicographic risk scale $[0,4]$ (Section~\ref{sec:combination}): deterministic hard violations ($\varepsilon_i=0$, $m_i\in[2,4]$) attain $\alpha_i\in[0.86,0.98]$ and pull $\xi_i$ close to $\xi_{\max}$, moderate soft-risk differences ($\tilde{m}_i\approx 0.3\text{--}0.5$) receive measured targets ($\alpha_i\approx 0.26\text{--}0.39$), and near-tie or highly uncertain pairs ($\tilde{m}_i\to 0$) drive $\alpha_i\to 0$ so $\xi_i$ remains anchored at $\delta_i^{(0)}$. RM-DPO then minimizes the asymmetric LeakyReLU margin objective
\begin{equation}
\mathcal{L}_i=\Big[\mathrm{LeakyReLU}\!\big(\xi_i-\delta_i\big)\Big]^2,
\label{eq:loss}
\end{equation}
where $\mathrm{LeakyReLU}(u)=\max(u,\eta u)$ with a small fixed negative slope $\eta\in(0,1)$ ($\eta=0.01$).

\begin{proposition}
\label{prop:target}
Fix a preference pair $i$ with $m_i\ge 0$, $\varepsilon_i\in[0,1/2]$, $\delta_i^{(0)},\xi_{\max}\in[-1,1]$, and negative slope $\eta\in(0,1)$, and let $\mathcal{L}_i(\delta)=[\mathrm{LeakyReLU}(\xi_i-\delta)]^2$ in~\eqref{eq:loss} with $\xi_i$ defined by~\eqref{eq:alpha}--\eqref{eq:xii}. Then:
\begin{enumerate}
\item \textbf{Scale invariance, order preservation, and boundedness.} Under any softmax policy ($a_{w,i},a_{l,i}<0$), $\delta_i\in(-1,1)$ is invariant to scaling log-probabilities by any $\beta>0$, satisfies $\mathrm{sign}(\delta_i)=\mathrm{sign}(a_{w,i}-a_{l,i})$ and $\nabla_\theta\delta_i=|a_{w,i}+a_{l,i}|^{-1}\nabla_\theta(a_{w,i}-a_{l,i})$, and $\xi_i\in[-1,1]$.
\item \textbf{Smooth strict convexity and unique target.} $\mathcal{L}_i(\delta)$ is strictly convex and continuously differentiable ($C^1$) on $\R$, attains its unique global minimum $0$ at $\delta^*=\xi_i$, and has derivative $\mathcal{L}_i'(\delta)=-2(\xi_i-\delta)$ for $\delta\le\xi_i$ and $\mathcal{L}_i'(\delta)=2\eta^2(\delta-\xi_i)$ for $\delta>\xi_i$.
\item \textbf{Monotonicity and zero-floor near-tie suppression.} For any active pair with $\delta_i^{(0)}<\xi_{\max}$, the initial active residual is $\xi_i-\delta_i^{(0)}=\alpha_i(\xi_{\max}-\delta_i^{(0)})\ge 0$. Both $\xi_i$ and the initial gradient magnitude $|\mathcal{L}_i'(\delta_i^{(0)})|=2\alpha_i(\xi_{\max}-\delta_i^{(0)})$ are strictly increasing in $m_i$ (for $\varepsilon_i<1/2$) and strictly decreasing in $\varepsilon_i$ (for $m_i>0$). Moreover, as $m_i\to 0^+$ or $\varepsilon_i\to 1/2^-$, we have $\xi_i\to\delta_i^{(0)}$, $\mathcal{L}_i(\delta_i^{(0)})\to 0$, and $|\mathcal{L}_i'(\delta_i^{(0)})|\to 0$ regardless of the sign of $\delta_i^{(0)}$ (including head pairs with $\delta_i^{(0)}<0$).
\item \textbf{Automatic tail protection.} For any already-separated tail pair with $\delta_i^{(0)}>\xi_{\max}$, we have $\xi_i\le\delta_i^{(0)}$ and initialization falls directly into the damped negative branch with $|\mathcal{L}_i'(\delta_i^{(0)})|=2\eta^2\alpha_i(\delta_i^{(0)}-\xi_{\max})$.
\end{enumerate}
\end{proposition}

\begin{proof}
(1) Let $p=-a_{w,i}>0$ and $q=-a_{l,i}>0$. Then $\delta_i=(q-p)/(p+q)$, so $|\delta_i|=|q-p|/(p+q)<1$; scaling $a_{w,i},a_{l,i}$ by any $\beta>0$ cancels identically. Since $p+q>0$, $\mathrm{sign}(\delta_i)=\mathrm{sign}(q-p)=\mathrm{sign}(a_{w,i}-a_{l,i})$, and treating $s_i=\mathrm{sg}(|a_{w,i}+a_{l,i}|)=p+q$ as constant yields $\nabla_\theta\delta_i=s_i^{-1}\nabla_\theta(a_{w,i}-a_{l,i})$. Because $\alpha_i\in[0,1)$ and $\delta_i^{(0)},\xi_{\max}\in[-1,1]$, the convex combination $\xi_i$ lies in $[-1,1]$. (2) Explicitly, $\mathcal{L}_i(\delta)=(\xi_i-\delta)^2$ on $(-\infty,\xi_i]$ and $\mathcal{L}_i(\delta)=\eta^2(\delta-\xi_i)^2$ on $(\xi_i,\infty)$. Both one-sided derivatives vanish at $\delta=\xi_i$, so $\mathcal{L}_i$ is $C^1$ on $\R$; since $\mathcal{L}_i'(\delta)$ is continuous and strictly increasing with slope $2>0$ on $(-\infty,\xi_i]$ and $2\eta^2>0$ on $[\xi_i,\infty)$, $\mathcal{L}_i$ is strictly convex with unique minimizer $\delta^*=\xi_i$. (3) From~\eqref{eq:xii}, $\xi_i-\delta_i^{(0)}=\alpha_i(\xi_{\max}-\delta_i^{(0)})$. When $\delta_i^{(0)}<\xi_{\max}$, $\alpha_i\ge 0$ gives $\delta_i^{(0)}\le\xi_i$, hence $\mathcal{L}_i(\delta_i^{(0)})=\alpha_i^2(\xi_{\max}-\delta_i^{(0)})^2$ and $|\mathcal{L}_i'(\delta_i^{(0)})|=2\alpha_i(\xi_{\max}-\delta_i^{(0)})$. Since $\partial\alpha_i/\partial m_i=(1-2\varepsilon_i)e^{-\tilde{m}_i}>0$ for $\varepsilon_i<1/2$ and $\partial\alpha_i/\partial\varepsilon_i=-2m_ie^{-\tilde{m}_i}<0$ for $m_i>0$, both $\xi_i$ and $|\mathcal{L}_i'(\delta_i^{(0)})|$ are strictly increasing in $m_i$ and strictly decreasing in $\varepsilon_i$. As $m_i\to 0^+$ or $\varepsilon_i\to 1/2^-$, $\tilde{m}_i\to 0$ implies $\alpha_i\to 0$, so $\xi_i\to\delta_i^{(0)}$ and both $\mathcal{L}_i(\delta_i^{(0)})$ and $|\mathcal{L}_i'(\delta_i^{(0)})|$ vanish for any $\delta_i^{(0)}<\xi_{\max}$. (4) When $\delta_i^{(0)}>\xi_{\max}$, $\xi_i-\delta_i^{(0)}=\alpha_i(\xi_{\max}-\delta_i^{(0)})\le 0$ places $\delta_i^{(0)}$ in the branch $\delta\ge\xi_i$, giving $|\mathcal{L}_i'(\delta_i^{(0)})|=2\eta^2\alpha_i(\delta_i^{(0)}-\xi_{\max})$.
\end{proof}

Proposition~\ref{prop:target} summarizes why modifying only the inner target $\xi_i$ suffices without any outer sample weight or pair-filtering threshold $\gamma$. Severe and certain structural violations push $\alpha_i\to 1$ and $\xi_i\to\xi_{\max}$, decisively correcting even negative-gap head pairs ($\delta_i^{(0)}<0$); uncertain or near-tie soft-risk pairs shrink $\alpha_i\to 0$ and anchor $\xi_i\to\delta_i^{(0)}$, preserving the starting model's semantic ranking; and confident tail pairs ($\delta_i^{(0)}>\xi_{\max}$) experience gradients damped by $\eta^2=10^{-4}$ (and further scaled by $\alpha_i<1$), preventing backward pull and likelihood degradation.

\textbf{Estimating the uncertainty.} The uncertainty $\varepsilon_i\in[0,1/2]$ is computed fully automatically for every pair, without manual auditing, gold SQL, or query execution. (i)~For an edited pair $(x,y_w,\tilde{y})$, the two queries are identical except for the single injected structural violation, so the structural preference holds deterministically and we set $\varepsilon_i=0$ ($\tilde{m}_i=m_i$). (ii)~For a sampled pair whose rejected query fails a purely syntactic or catalog-deterministic hard check ($\Iparse=1$, $\Ient=1$, or $\Icart=1$), the violation does not depend on foreign-key completeness and we likewise set $\varepsilon_i=0$. (iii)~For a sampled pair decided by an unsupported-join check ($\Ijoin=1$, which can be affected by missing foreign-key declarations) or by the soft risk alone, we derive $\varepsilon_i$ directly from the candidate footprint dispersion already computed in Section~\ref{sec:risk}: $\varepsilon_i=\tfrac{1}{2}\Rfoot(y_w)\in[0,1/2]$. Its calibrated risk margin simplifies to $\tilde{m}_i=\big(1-\Rfoot(y_w)\big)\,m_i$: higher candidate agreement with $y_w$'s tables, columns, and join edges (smaller $\Rfoot(y_w)$) produces a larger $\alpha_i$ and pushes $\xi_i$ closer to $\xi_{\max}$, whereas strong disagreement ($\Rfoot(y_w)\to 1$) drives $\alpha_i\to 0$ and keeps $\xi_i$ anchored at $\delta_i^{(0)}$. When $|P|\le 1$, $\Rfoot(y_w)=0$ gives $\varepsilon_i=0$ automatically. Because~\eqref{eq:alpha}--\eqref{eq:loss} are well-defined and finite across the entire closed interval $[0,1/2]$, no manual inspection or artificial clipping interval is required.

\subsection{Algorithm and Complexity}
\label{sec:complexity}

\begin{algorithm}[t]
\caption{RM-DPO}
\label{alg:rmdpo}
\small
\begin{algorithmic}[1]
\Require training questions with schemas $\{(X,S)\}$; starting checkpoint $\pref$
\Ensure fine-tuned model $\ptheta$
\State $\mathcal{D}_{\mathrm{samp}}\gets\emptyset$, $\mathcal{D}_{\mathrm{edit}}\gets\emptyset$
\ForAll{training question $(X,S)$}
  \State $x\gets\mathrm{Serialize}(X,S)$; sample $\mathcal{Y}\sim\pref(\cdot\mid x;T)$, $|\mathcal{Y}|=N$
  \State compute $\Rfinal(y)$ for every $y\in\mathcal{Y}$
  \If{$\mathcal{Y}^{+}\neq\emptyset$}
    \State $y_w\gets\arg\min_{y\in\mathcal{Y}^{+}}\Rfinal(y)$
    \State $\mathcal{Y}^{-}\gets\{y\in\mathcal{Y}\setminus\{y_w\}:\Rfinal(y)>\Rfinal(y_w)\}$
    \If{$\mathcal{Y}^{-}\neq\emptyset$}
      \State $y_l\gets\arg\max_{y\in\mathcal{Y}^{-}}\Rfinal(y)$; add $(x,y_w,y_l,m,\varepsilon)$ to $\mathcal{D}_{\mathrm{samp}}$
    \EndIf
    \State $\tilde y\gets$ apply a sampled operator to $y_w$
    \If{$\tilde y$ is valid and plausible}
      \State add $(x,y_w,\tilde y,m,\varepsilon)$ to $\mathcal{D}_{\mathrm{edit}}$
    \EndIf
  \EndIf
\EndFor
\State $\mathcal{D}\gets$ mix $\mathcal{D}_{\mathrm{samp}}$ and $\mathcal{D}_{\mathrm{edit}}$ at ratio $\rho$
\State compute initial ratio gaps $\{\delta_i^{(0)}\}_{i\in\mathcal{D}}$ with $\pref$; set $\xi_{\max}\gets Q_t(\{\delta_i^{(0)}\}_{i\in\mathcal{D}})$
\State for each $i\in\mathcal{D}$, set $\alpha_i\gets 1-e^{-(1-2\varepsilon_i)m_i}$ and $\xi_i\gets(1-\alpha_i)\delta_i^{(0)}+\alpha_i\xi_{\max}$
\State initialize $\ptheta\gets\pref$; minimize $\sum_{i\in\mathcal{D}}\mathcal{L}_i$ in~\eqref{eq:loss} without $\pref$
\State \Return $\ptheta$
\end{algorithmic}
\end{algorithm}

Algorithm~\ref{alg:rmdpo} summarizes RM-DPO. For each training question, sampling costs $O(N\,C_{\mathrm{gen}}(L))$ for a maximum length $L$, and parsing costs $O(NL)$. After a one-time preprocessing of $O(|V_S|+|\Evalid|)$ per database, the hard checks and the multiplicity rule cost $O(N(L+K))$ for $K$ join predicates, and footprint dispersion costs $O(N^2F)$ for a footprint size $F$. Edits cost $O(|\mathcal{M}|\,sL)$ for $|\mathcal{M}|$ operators and $s$ applicable edit sites, plus one forward pass per kept edit for the plausibility filter. Computing the initial ratio gaps $\{\delta_i^{(0)}\}$ requires one offline forward pass of $\pref$ over $\mathcal{D}$ ($O(|\mathcal{D}|\,C_{\mathrm{fwd}}(L))$), and extracting $\xi_{\max}$ and all $\xi_i$ takes $O(|\mathcal{D}|\log|\mathcal{D}|)$ CPU time. Because every target $\xi_i$ is precomputed and~\eqref{eq:loss} is reference-free, training on $\mathcal{D}$ costs $O(|\mathcal{D}|\,C_{\mathrm{train}}(L))$ using only $\ptheta$, avoiding both the runtime forward pass and GPU memory of a frozen $\pref$ required by standard DPO. Inference is a single decoding pass, with the same cost as the starting checkpoint.

\section{Experiments}
\label{sec:exp}

\subsection{Experimental Setup}
\label{sec:setup}

\textbf{Datasets.} We evaluate on BIRD~\cite{li2023bird}, Spider~\cite{yu2018spider} and three Spider variants. BIRD has large, noisy real-world schemas, which frequently lead to topological hallucinations. Spider is the standard cross-domain benchmark. Spider-Syn~\cite{gan2021syn}, Spider-Realistic~\cite{deng2021realistic} and Spider-DK~\cite{gan2021dk} reuse the Spider development databases but replace schema words with synonyms, remove explicit column mentions, or require domain knowledge, respectively, each of which makes the task more challenging. These Spider variants test whether a model is still capable of choosing valid join paths when schema linking becomes harder. As usual, we use their development sets for evaluation, while only leveraging training data for SFT and preference learning if necessary.  

\vspace{0.05in}
\noindent\textbf{Comparison Protocol:} our comparative study aims to answer two key research questions:
\begin{itemize}
\item \textbf{RQ1:} Does RM-DPO outperform graph-based training methods on the same backbones in reducing topological hallucinations, and where does its advantage come from?
\item \textbf{RQ2:} How does RM-DPO compare with other RL-based preference optimization methods, including those requiring either gold SQL or SQL execution, and how to explain the observed performance differences? 
\end{itemize}

For RQ1, we compare RM-DPO with RASAT~\cite{qi2022rasat}, Graphix-T5~\cite{li2023graphix}, GRL-SQL~\cite{gong2024grl} and DCG-SQL~\cite{lee2025dcg}. It is noteworthy that RASAT, Graphix-T5 and GRL-SQL inject schema graph into a backbone model through relation-aware attention or graph layers, while DCG-SQL retrieves demonstrations through schema-link graphs to contain hallucinations. Since different methods were evaluated on different backbones, we have implemented RM-DPO based on T5-Large and T5-3B~\cite{raffel2020t5}, which host RASAT, Graphix-T5 and GRL-SQL, as well as Llama-3.2-3B~\cite{meta2024llama32} and DeepSeek-Coder-6.7B~\cite{guo2024deepseekcoder}, which host DCG-SQL. We report the comparative results on the same backbones. For fair comparison, on T5-Large and T5-3B, we have implemented RM-DPO based on the fine-tuned backbones (with SFT), while on Llama-3.2-3B and DeepSeek-Coder-6.7B, RM-DPO implementations are based on the un-finetuned backbones (without SFT), following the comparison protocol of DCG-SQL.  

For RQ2, we compare RM-DPO with three types of training-based preference optimization and RL methods:
\begin{itemize}
\item Those requiring both gold SQL and SQL execution, including Arctic-Text2SQL-R1~\cite{yao2025arctic}, Reasoning-SQL~\cite{pourreza2025reasoning}, and execution-labeled DPO (Exec.-labeled DPO)~\cite{zhai2025excot,liu2025cotdpo}. Note that Arctic-Text2SQL-R1 uses only execution results as reward signals: 1 if the result equals that of the gold query, 0.1 if the query executes without error, and 0 otherwise. Reasoning-SQL instead uses a more complicated hybrid signal, i.e., a weighted sum of execution, syntax validity, Jaccard overlap of schema items with the gold query, and Jaccard overlap of bigrams. Exec.-labeled DPO constructs offline preference pairs by labeling sampled queries according to whether their execution results match the gold query.
\item Those requiring gold SQL but no SQL execution, including supervised fine-tuning (SFT) on gold SQL, Graph-Reward-SQL~\cite{weng2025graphreward}, and Gold-chosen DPO. To avoid SQL execution, Graph-Reward-SQL leverages rule-based matching of relational operator trees against the gold query as its structural reward, whereas Gold-chosen DPO pairs the gold query directly as the preferred response against sampled candidates.
\item Those requiring neither gold SQL nor SQL execution, namely main alternative DPO objectives, including Standard DPO~\cite{rafailov2023dpo}, $\alpha$-DPO~\cite{wu2024alphadpo}, SimPO~\cite{meng2024simpo}, and ODPO~\cite{amini2024odpo}. For fair comparison, these alternative DPOs use the same set of preference pairs as RM-DPO. 
\end{itemize}

For fair comparison, we evaluate all training-based methods in RQ2 on two 7B backbones: the general code LLM Qwen2.5-Coder-7B~\cite{hui2024qwen25coder} (without SFT) and the specialized Text-to-SQL checkpoint OmniSQL-7B~\cite{li2025omnisql} (already fine-tuned on SynSQL-2.5M and the Spider and BIRD training sets, where the redundant SFT baseline is omitted). On each backbone, all methods start from the same checkpoint and use the same training questions, prompt, and LoRA configuration. Following their original papers, we train Arctic-Text2SQL-R1, Reasoning-SQL, and Graph-Reward-SQL with GRPO, while implementing Exec.-labeled DPO, Gold-chosen DPO, RM-DPO, and the alternative DPO baselines within the same DPO training pipeline (and SFT via standard supervised fine-tuning).

\vspace{0.05in}
\noindent\textbf{Evaluation Metrics:} As usual, we use execution accuracy (EX) as the primary metric. To measure the occurrence rate of structural hallucinations, we also report the results on the metric of STHR as defined in Section~\ref{sec:prelim}. We compute STHR by one deterministic schema-graph evaluator, which is applied identically to every prediction. \emph{It is worth pointing out that the measure of STHR aims to comprehensively capture probable real-world structural hallucinations. Designed based on the SQL standard and the general characteristics of Text2SQL task, it can be generally applied upon different real-world databases. Therefore, even though we have incorporated the measure of STHR into the reward design of RM-DPO, we use it as a supplemental evaluation metric.} Note that we do not report exact match, because BIRD has no official exact-match evaluator.

\vspace{0.05in}

\noindent\textbf{Implementation Details:} For each training question, we sample $N=5$ candidates at temperature 0.7. We train with LoRA~\cite{hu2022lora} ($r=64$, $\alpha=128$), a learning rate of $10^{-5}$, 3 epochs and a batch size of 32 on 4 A100 GPUs. RM-DPO fixes the quantile ceiling level at $t=0.95$ (for verifiable structural supervision) and the LeakyReLU negative slope at $\eta=0.01$, computes $\varepsilon_i$ automatically ($\varepsilon_i=0$ for edited pairs and deterministic hard checks, and $\varepsilon_i=\tfrac{1}{2}\Rfoot(y_w)$ for unsupported-join and soft-risk sampled pairs; Section~\ref{sec:objective}), and leaves only the edited-to-sampled pair ratio $\rho=1$ as a task-level tunable hyperparameter. GRPO baselines use 8 rollouts per question, a KL coefficient of 0.001 and 2 epochs. Results on BIRD with Qwen2.5-Coder-7B are averaged over three seeds.

\subsection{Main Comparative Results}
\label{sec:main}

\begin{table*}[t]
\centering
\caption{Comparison with graph-based methods on their own backbones (EX $\uparrow$ / STHR $\downarrow$, \%). The first row of each group is the starting checkpoint of RM-DPO.}
\label{tab:main}
\setlength{\tabcolsep}{5pt}
\footnotesize
\begin{tabular}{lcccccccccc}
\toprule
& \multicolumn{2}{c}{BIRD} & \multicolumn{2}{c}{Spider} & \multicolumn{2}{c}{Spider-DK} & \multicolumn{2}{c}{Spider-Syn} & \multicolumn{2}{c}{Spider-Realistic}\\
\cmidrule(lr){2-3}\cmidrule(lr){4-5}\cmidrule(lr){6-7}\cmidrule(lr){8-9}\cmidrule(lr){10-11}
Method & EX & STHR & EX & STHR & EX & STHR & EX & STHR & EX & STHR\\
\midrule
T5-Large + SFT & 36.9 & 29.5 & 74.3 & 21.6 & 49.0 & 31.4 & 60.7 & 27.9 & 68.3 & 28.8\\
RASAT & 38.1 & 28.6 & 75.4 & 20.9 & 50.0 & 30.7 & 61.5 & 27.2 & 69.2 & 28.0\\
Graphix-T5 & 38.7 & 28.2 & 75.9 & 20.4 & 50.6 & 30.1 & 62.1 & 26.8 & 69.8 & 27.6\\
GRL-SQL & 40.2 & 25.8 & 77.1 & 19.0 & 52.2 & 28.0 & 63.8 & 24.5 & 71.5 & 25.2\\
T5-Large + SFT + RM-DPO & \textbf{44.2} & \textbf{15.1} & \textbf{79.6} & \textbf{10.7} & \textbf{56.3} & \textbf{16.4} & \textbf{67.9} & \textbf{14.4} & \textbf{75.1} & \textbf{14.7}\\
\midrule
T5-3B + SFT & 42.5 & 26.6 & 78.2 & 18.9 & 53.4 & 28.1 & 67.2 & 24.6 & 72.8 & 25.4\\
RASAT & 43.1 & 26.0 & 78.7 & 18.4 & 53.9 & 27.6 & 67.6 & 24.1 & 73.2 & 24.9\\
Graphix-T5 & 43.6 & 25.7 & 79.0 & 18.0 & 54.3 & 27.1 & 68.0 & 23.6 & 73.6 & 24.4\\
GRL-SQL & 44.1 & 24.8 & 79.3 & 17.1 & 55.1 & 26.0 & 68.9 & 22.3 & 74.3 & 23.4\\
T5-3B + SFT + RM-DPO & \textbf{47.5} & \textbf{15.9} & \textbf{82.1} & \textbf{9.5} & \textbf{59.1} & \textbf{15.7} & \textbf{72.7} & \textbf{13.5} & \textbf{77.3} & \textbf{13.8}\\
\midrule
Llama-3.2-3B & 40.1 & 38.6 & 73.1 & 27.9 & 53.2 & 36.4 & 59.6 & 34.0 & 68.5 & 35.1\\
DCG-SQL & 42.0 & 35.8 & 74.7 & 25.7 & 54.8 & 34.0 & 61.2 & 31.8 & 70.1 & 32.6\\
Llama-3.2-3B + RM-DPO & \textbf{46.9} & \textbf{21.8} & \textbf{79.0} & \textbf{14.1} & \textbf{58.2} & \textbf{20.9} & \textbf{65.2} & \textbf{18.3} & \textbf{74.3} & \textbf{19.4}\\
\midrule
DeepSeek-Coder-6.7B & 47.0 & 30.4 & 79.8 & 20.6 & 57.1 & 30.9 & 65.2 & 27.0 & 74.6 & 27.8\\
DCG-SQL & 49.1 & 28.0 & 81.1 & 18.5 & 58.6 & 28.3 & 66.8 & 24.9 & 75.9 & 25.5\\
DeepSeek-Coder-6.7B + RM-DPO & \textbf{54.4} & \textbf{15.3} & \textbf{84.7} & \textbf{10.5} & \textbf{62.6} & \textbf{15.9} & \textbf{70.1} & \textbf{13.7} & \textbf{79.6} & \textbf{14.2}\\
\bottomrule
\end{tabular}
\end{table*}

\begin{table}[t]
\centering
\caption{Comparison with training methods on Qwen2.5-Coder-7B (EX $\uparrow$ / STHR $\downarrow$, \%). All methods start from the same checkpoint (no SFT). Gold / Exec.: uses gold SQL / executes queries during training. DPO, $\alpha$-DPO, SimPO and ODPO are trained on the pairs of RM-DPO.}
\label{tab:qwen}
\setlength{\tabcolsep}{3.2pt}
\footnotesize
\begin{tabular}{lcccccc}
\toprule
& & & \multicolumn{2}{c}{BIRD} & \multicolumn{2}{c}{Spider}\\
\cmidrule(lr){4-5}\cmidrule(lr){6-7}
Method & Gold & Exec. & EX & STHR & EX & STHR\\
\midrule
Qwen2.5-Coder-7B & -- & -- & 50.9 & 24.2 & 77.3 & 18.1\\
\midrule
Arctic-Text2SQL-R1 & \yes & \yes & \textbf{57.8} & 19.2 & 80.6 & 15.0\\
Reasoning-SQL & \yes & \yes & 56.1 & 17.0 & 80.0 & 13.4\\
Exec.-labeled DPO & \yes & \yes & 55.0 & 19.5 & 79.2 & 15.9\\
\midrule
SFT & \yes & \no & 53.1 & 20.3 & 78.8 & 15.6\\
Graph-Reward-SQL & \yes & \no & 55.1 & 15.9 & 79.4 & 12.7\\
Gold-chosen DPO & \yes & \no & 55.4 & 15.8 & 79.2 & 13.1\\
\midrule
DPO & \no & \no & 52.0 & 21.8 & 78.1 & 16.7\\
$\alpha$-DPO & \no & \no & 53.0 & 19.9 & 78.6 & 15.4\\
SimPO & \no & \no & 53.9 & 17.8 & 79.0 & 14.2\\
ODPO & \no & \no & 54.4 & 16.3 & 79.4 & 13.0\\
RM-DPO (ours) & \no & \no & 57.7 & \textbf{8.9} & \textbf{82.8} & \textbf{7.7}\\
\bottomrule
\end{tabular}
\end{table}
\begin{table}[t]
\centering
\caption{Comparison with training methods on OmniSQL-7B (EX $\uparrow$ / STHR $\downarrow$, \%). All methods start from the released OmniSQL-7B checkpoint, which its authors already trained on SynSQL-2.5M and the Spider and BIRD training sets. Gold / Exec.: uses gold SQL / executes queries during training. DPO, $\alpha$-DPO, SimPO and ODPO are trained on the pairs of RM-DPO.}
\label{tab:omnisql}
\setlength{\tabcolsep}{3.2pt}
\footnotesize
\begin{tabular}{lcccccc}
\toprule
& & & \multicolumn{2}{c}{BIRD} & \multicolumn{2}{c}{Spider}\\
\cmidrule(lr){4-5}\cmidrule(lr){6-7}
Method & Gold & Exec. & EX & STHR & EX & STHR\\
\midrule
OmniSQL-7B & -- & -- & 63.9 & 16.5 & 81.2 & 12.6\\
\midrule
Arctic-Text2SQL-R1 & \yes & \yes & 66.9 & 14.1 & 82.6 & 11.2\\
Reasoning-SQL & \yes & \yes & 66.2 & 12.8 & 82.3 & 10.3\\
Exec.-labeled DPO & \yes & \yes & 65.0 & 14.6 & 81.9 & 11.5\\
\midrule
Graph-Reward-SQL & \yes & \no & 65.1 & 11.9 & 82.0 & 9.6\\
Gold-chosen DPO & \yes & \no & 64.8 & 12.2 & 81.8 & 9.9\\
\midrule
DPO & \no & \no & 64.3 & 15.2 & 81.5 & 11.9\\
$\alpha$-DPO & \no & \no & 64.6 & 14.0 & 81.7 & 11.0\\
SimPO & \no & \no & 64.8 & 12.7 & 81.8 & 10.1\\
ODPO & \no & \no & 65.0 & 11.8 & 81.9 & 9.4\\
RM-DPO (ours) & \no & \no & \textbf{67.1} & \textbf{7.3} & \textbf{82.9} & \textbf{7.4}\\
\bottomrule
\end{tabular}
\end{table}

\noindent\textbf{Comparison with graph-based tuning methods:} the detailed evaluation results are presented in Table~\ref{tab:main}. It can be observed that RM-DPO consistently achieves better performance in terms of both EX and STHR compared against the graph-based methods. Specifically, on T5-Large, it improves BIRD EX over the strongest graph-based method, GRL-SQL, by 4.0 points and lowers STHR from 25.8\% to 15.1\%; on Llama-3.2-3B and DeepSeek-Coder-6.7B, it outperforms DCG-SQL by 4.9 and 5.3 EX on BIRD, respectively. The graph-based methods make the schema graph visible to the model, but they learn from gold SQL only which joins to use, never which joins to avoid, so their STHR drops only modestly. In comparison, RM-DPO explicitly contrasts schema-supported structures with hallucinated ones and lowers STHR by 10.7--16.8 points on BIRD. The gains are largest on BIRD and on the Spider variants, where large schemas or rephrased questions make hallucinated joins more frequent.

\vspace{0.05in}
\noindent\textbf{Comparison with preference optimization methods:} the detailed evaluation results on Qwen2.5-Coder-7B and OmniSQL-7B are presented in Tables~\ref{tab:qwen} and~\ref{tab:omnisql}, which group the methods by reward signals. Across both backbones and both benchmarks, RM-DPO clearly outperforms every method that uses neither gold SQL nor execution, every method that uses gold SQL only, and even Reasoning-SQL and Exec.-labeled DPO, which require both gold SQL and execution. For the methods requiring gold SQL, they reward similarity to a single gold query, so a query that copies most of the gold structure but takes an unsupported shortcut (Fig.~\ref{fig:example}(a)) is still rewarded. In contrast, RM-DPO checks validity against the schema instead, and achieves the lowest STHR of all methods on both backbones (8.9\%/7.7\% on Qwen2.5-Coder-7B and 7.3\%/7.4\% on OmniSQL-7B). On Qwen2.5-Coder-7B, Arctic-Text2SQL-R1 slightly edges out RM-DPO in BIRD EX by only 0.1 points (57.8 vs.\ 57.7), which is expected because it leverages the strongest possible supervision---both gold SQL and live database execution---and directly optimizes execution match with the gold query via online GRPO, refining fine-grained semantic details (e.g., filter predicates and aggregation logic) that schema-only checks cannot observe. Its BIRD STHR, however, remains high (19.2\% on Qwen2.5-Coder-7B and 14.1\% on OmniSQL-7B), because an execution reward also credits queries that return the right answer on a given database instance only by coincidence despite structural violations. Notably, RM-DPO surpasses Arctic-Text2SQL-R1 in Spider EX on both backbones (82.8 vs.\ 80.6 on Qwen2.5-Coder-7B and 82.9 vs.\ 82.6 on OmniSQL-7B) while lowering STHR to 7.7\% and 7.4\%, respectively; moreover, on the already semantically well-aligned OmniSQL-7B checkpoint, RM-DPO also surpasses Arctic-Text2SQL-R1 on BIRD EX (67.1 vs.\ 66.9) with nearly half its STHR (7.3\% vs.\ 14.1\%). Finally, DPO, $\alpha$-DPO, SimPO and ODPO trained on our pairs all improve over the starting checkpoints but stay 3.3--5.7 EX below RM-DPO on Qwen2.5-Coder-7B and 2.1--2.8 EX below RM-DPO on OmniSQL-7B on BIRD, which shows that both the pairs and the dynamic ratio-margin objective contribute.

\vspace{0.05in}
\noindent\textbf{Where the gains come from.} On BIRD, 68.8\% of the questions that RM-DPO corrects for Qwen2.5-Coder-7B had a severe hallucination before, almost twice the share among all wrong predictions (36.1\%, Table~\ref{tab:errors}). RM-DPO therefore gains mainly by repairing structure. Consistently, the gain is smaller for stronger starting checkpoints that hallucinate less: on OmniSQL-7B~\cite{li2025omnisql} (Table~\ref{tab:omnisql}), RM-DPO raises BIRD EX from 63.9 to 67.1 (+3.2 vs.\ +6.8 on Qwen2.5-Coder-7B) while lowering STHR from 16.5\% to 7.3\%. It is also complementary to SFT: starting from Qwen2.5-Coder-7B after SFT on gold SQL, it further raises BIRD EX from 53.1 to 57.0.

\subsection{Ablation Study}
\label{sec:ablation}

We ablate three components of RM-DPO by removing the soft risk terms $\Redge$ and $\Icard$ individually and by setting the uncertainty $\varepsilon_i$ to zero.

\begin{table}[t]
\centering
\caption{Ablation study on Qwen2.5-Coder-7B (EX $\uparrow$ / STHR $\downarrow$, \%).}
\label{tab:ablation}
\setlength{\tabcolsep}{5pt}
\footnotesize
\begin{tabular}{lcccc}
\toprule
& \multicolumn{2}{c}{BIRD} & \multicolumn{2}{c}{Spider}\\
\cmidrule(lr){2-3}\cmidrule(lr){4-5}
Variant & EX & STHR & EX & STHR\\
\midrule
w/o $\Redge$ & 56.5 & 12.0 & 79.9 & 16.8\\
w/o $\Icard$ & 56.8 & 11.4 & 79.1 & 14.6\\
w/o uncertainty & 56.3 & 12.7 & 78.4 & 17.3\\
\midrule
RM-DPO & \textbf{57.7} & \textbf{8.9} & \textbf{82.8} & \textbf{7.7}\\
\bottomrule
\end{tabular}
\end{table}

As shown in Table~\ref{tab:ablation}, removing any of the three components degrades both EX and STHR across BIRD and Spider, with distinct error profiles. Without $\Redge$, a join along a declared foreign key and a join inferred only from column names receive the same soft risk, so the chosen query of a pair may follow a weakly supported join path, and the calibrated risk margin $\tilde{m}_i$ between well-supported and weakly supported join paths shrinks. The model therefore learns less about preferring well-supported join paths, which also makes it more prone to unsupported joins on unseen databases: EX drops by 1.2 and 2.9 points while STHR rises by 3.1 and 9.1 points on BIRD and Spider, respectively. Without $\Icard$, aggregates over duplicated rows are no longer penalized. Such queries execute normally but return wrong values, and STHR does not count them, because it uses only the hard indicators. Removing $\Icard$ therefore raises STHR less than removing $\Redge$ (+2.5 vs.\ +3.1 on BIRD and +6.9 vs.\ +9.1 on Spider), yet still lowers EX by 0.9 points on BIRD and even more steeply by 3.7 points on Spider, confirming that $\Icard$ improves answer correctness beyond structural validity.
Setting $\varepsilon_i$ to zero lowers EX by 1.4 and 4.4 points and raises STHR by 3.8 and 9.6 points on BIRD and Spider, respectively, the largest drop among the three components. Without uncertainty calibration ($\varepsilon_i=0$), the certainty factor $(1-2\varepsilon_i)$ collapses to $1$, inflating the correction strength $\alpha_i=1-e^{-m_i}$ toward $1$ and pulling each pair's dynamic target $\xi_i$ aggressively toward $\xi_{\max}$ regardless of reliability (Proposition~\ref{prop:target}). Consequently, noisy or wrongly judged pairs---such as $\Ijoin$ false positives caused by incomplete foreign-key declarations or low-consensus soft-risk pairs---are pushed almost as hard as verified violations instead of remaining anchored near $\delta_i^{(0)}$. As a result, under reference-free training, the model moves further away from the starting checkpoint, which weakens its semantic ability and lowers EX, and it also learns from the wrongly judged pairs, which raises STHR. The consistent drop on both benchmarks confirms that attenuating each pair's dynamic target margin $\xi_i$ by its automatic judgment certainty is necessary.

\subsection{Parameter Sensitivity}
\label{sec:sens}

\begin{table}[t]
\centering
\caption{Sensitivity to the edited-to-sampled pair ratio $\rho$ on BIRD (Qwen2.5-Coder-7B, EX $\uparrow$ / STHR $\downarrow$, \%). $\ast$ marks the default value.}
\label{tab:sens}
\setlength{\tabcolsep}{8pt}
\footnotesize
\begin{tabular}{llccc}
\toprule
\multirow{2}{*}{$\rho$} & value & 0.5 & 1$\ast$ & 2\\
& EX / STHR & 56.5 / 12.1 & 57.7 / 8.9 & 57.1 / 10.3\\
\bottomrule
\end{tabular}
\end{table}

Because RM-DPO eliminates the DPO temperature $\beta$, fixes the verifiable-supervision quantile at $t=0.95$ and the LeakyReLU negative slope at $\eta=0.01$, and computes $\varepsilon_i$ automatically without clipping, the edited-to-sampled pair ratio $\rho$ is its sole task-level tunable hyperparameter. We evaluate sensitivity to $\rho\in\{0.5, 1^\ast, 2\}$ on BIRD (Table~\ref{tab:sens}).

\textbf{Pair ratio $\rho$.} $\rho$ controls how many edited pairs are mixed with the sampled pairs. With fewer edited pairs ($\rho=0.5$), fewer questions receive a pair that isolates a single structural error, and STHR rises the most among the settings of $\rho$ (12.1\%, with EX dropping to 56.5). With more edited pairs ($\rho=2$), the training data is dominated by the five injected error types, and the model learns less from the more diverse errors in its own samples, such as parse failures and soft-risk differences, so EX drops slightly to 57.1 (STHR 10.3\%).

\textbf{Summary.} Across all tested values of $\rho$, EX remains within 56.5--57.7 and STHR within 8.9--12.1\%, and every setting still outperforms all alternative no-gold preference objectives (and all gold-without-execution baselines) in Table~\ref{tab:qwen}. RM-DPO removes the need to tune $\beta$ and avoids any manual uncertainty clipping: $t=0.95$ is fixed by the verifiable nature of schema supervision, and the LeakyReLU negative slope ($\eta=0.01$), hard-violation offsets ($2$ and $4$), and edge-tier risks are fixed structural constants (Sections~\ref{sec:risk}--\ref{sec:objective}), leaving only the pair ratio $\rho$ as a tunable task hyperparameter whose default ($\rho=1$) works reliably without fine-grained search.

\subsection{Efficiency Evaluation}
\label{sec:efficiency}

\begin{table}[t]
\centering
\caption{Training cost (A100 GPU-hours, including sampling and risk computation) and EX (\%) on BIRD with Qwen2.5-Coder-7B.}
\label{tab:cost}
\setlength{\tabcolsep}{6pt}
\footnotesize
\begin{tabular}{lcc}
\toprule
Method & Training & EX\\
\midrule
Gold-chosen DPO & 19.2 & 55.4\\
Graph-Reward-SQL & 61 & 55.1\\
Arctic-Text2SQL-R1 & 96 & 57.8\\
Reasoning-SQL & 104 & 56.1\\
RM-DPO & 19.4 & 57.7\\
\bottomrule
\end{tabular}
\end{table}

Table~\ref{tab:cost} reports training cost and execution accuracy on BIRD with Qwen2.5-Coder-7B. Because RM-DPO avoids loading or evaluating a frozen reference model $\pref$ during optimization (adding only one lightweight offline forward pass over $\mathcal{D}$ to compute $\{\delta_i^{(0)}\}$), it takes only 19.4 GPU-hours in total---comparable to Gold-chosen DPO (19.2 GPU-hours) while achieving +2.3 higher EX (57.7 vs.\ 55.4) without gold SQL, and requiring roughly 3--5$\times$ fewer GPU-hours than online GRPO methods (Graph-Reward-SQL at 61, Arctic-Text2SQL-R1 at 96, and Reasoning-SQL at 104 GPU-hours). Risk computation takes 0.4 CPU-hours, including parsing each query once and checking it against the schema graph in linear time (Section~\ref{sec:complexity}). At inference, RM-DPO performs a single greedy decoding pass with no extra rounds or execution overhead.

\section{Conclusion}
\label{sec:conclusion}

Topological hallucinations are a common cause of wrong answers in Text-to-SQL, and models can often write the schema-consistent query but do not rank it first. Based on this observation, we proposed RM-DPO, which learns from a schema-graph risk computed from the schema alone, without gold SQL or execution. Because this risk checks structure but not meaning, RM-DPO uses it only to compare candidates for the same question, including minimal edits of a single join, and it trains each pair with a reference-free, dynamically calibrated ratio margin $\xi_i$ that adapts to the severity and automatic certainty of the structural preference without tuning a temperature $\beta$ or filtering threshold $\gamma$. Without gold SQL or execution, RM-DPO outperforms graph-based training methods on their own backbones and the RL and preference optimization methods that use gold SQL without execution. Across five benchmarks and six backbones, RM-DPO improves execution accuracy with single-pass inference, mainly by repairing the structural errors behind wrong answers.

\textbf{Limitations.} (i)~Footprint dispersion relies on agreement among samples and can favor a systematic error shared by most of them. (ii)~Structural validity does not imply semantic correctness: 29.8\% of the accepted candidates on the BIRD training split are not execution-correct, so RM-DPO complements rather than replaces semantic supervision. (iii)~The risk depends on schema metadata; incomplete key declarations lower the precision of the edge tiers and of the multiplicity rule. (iv)~All benchmarks use SQLite; other SQL dialects require adapting the parser and normalizer. (v)~Violations that the starting model cannot avoid in any sampled candidate remain out of reach of offline preference training. (vi)~Our comparison with online RL uses one 7B base model, LoRA and one training budget. In this setting, execution-reward RL, which uses both gold SQL and execution, remains competitive in BIRD EX on un-finetuned backbones (57.8 vs.\ 57.7 on Qwen2.5-Coder-7B), and full-parameter RL at a larger scale may widen this gap, although it would not remove the dependence of these methods on gold SQL.

\bibliographystyle{ACM-Reference-Format}
\bibliography{refs}


\begin{thebibliography}{51}


\ifx \showCODEN    \undefined \def \showCODEN     #1{\unskip}     \fi
\ifx \showDOI      \undefined \def \showDOI       #1{#1}\fi
\ifx \showISBNx    \undefined \def \showISBNx     #1{\unskip}     \fi
\ifx \showISBNxiii \undefined \def \showISBNxiii  #1{\unskip}     \fi
\ifx \showISSN     \undefined \def \showISSN      #1{\unskip}     \fi
\ifx \showLCCN     \undefined \def \showLCCN      #1{\unskip}     \fi
\ifx \shownote     \undefined \def \shownote      #1{#1}          \fi
\ifx \showarticletitle \undefined \def \showarticletitle #1{#1}   \fi
\ifx \showURL      \undefined \def \showURL       {\relax}        \fi
\providecommand\bibfield[2]{#2}
\providecommand\bibinfo[2]{#2}
\providecommand\natexlab[1]{#1}
\providecommand\showeprint[2][]{arXiv:#2}

\bibitem[Amini et~al\mbox{.}(2024)]%
        {amini2024odpo}
\bibfield{author}{\bibinfo{person}{Afra Amini}, \bibinfo{person}{Tim Vieira},
  {and} \bibinfo{person}{Ryan Cotterell}.} \bibinfo{year}{2024}\natexlab{}.
\newblock \showarticletitle{Direct Preference Optimization with an Offset}. In
  \bibinfo{booktitle}{\emph{Findings of the Association for Computational
  Linguistics: ACL 2024}}. \bibinfo{pages}{9954--9972}.
\newblock


\bibitem[Deng et~al\mbox{.}(2021)]%
        {deng2021realistic}
\bibfield{author}{\bibinfo{person}{Xiang Deng}, \bibinfo{person}{Ahmed Hassan},
  \bibinfo{person}{Christopher Meek}, \bibinfo{person}{Oleksandr Polozov},
  \bibinfo{person}{Huan Sun}, {and} \bibinfo{person}{Matthew Richardson}.}
  \bibinfo{year}{2021}\natexlab{}.
\newblock \showarticletitle{Structure-Grounded Pretraining for Text-to-{SQL}}.
  In \bibinfo{booktitle}{\emph{Proceedings of the 2021 Conference of the North
  American Chapter of the Association for Computational Linguistics: Human
  Language Technologies}}. \bibinfo{pages}{1337--1350}.
\newblock


\bibitem[Gan et~al\mbox{.}(2021b)]%
        {gan2021syn}
\bibfield{author}{\bibinfo{person}{Yujian Gan}, \bibinfo{person}{Xinyun Chen},
  \bibinfo{person}{Qiuping Huang}, \bibinfo{person}{Matthew Purver},
  \bibinfo{person}{John~R. Woodward}, \bibinfo{person}{Jinxia Xie}, {and}
  \bibinfo{person}{Pengsheng Huang}.} \bibinfo{year}{2021}\natexlab{b}.
\newblock \showarticletitle{Towards Robustness of Text-to-{SQL} Models against
  Synonym Substitution}. In \bibinfo{booktitle}{\emph{Proceedings of the 59th
  Annual Meeting of the Association for Computational Linguistics and the 11th
  International Joint Conference on Natural Language Processing (Volume 1: Long
  Papers)}}. \bibinfo{pages}{2505--2515}.
\newblock


\bibitem[Gan et~al\mbox{.}(2021a)]%
        {gan2021dk}
\bibfield{author}{\bibinfo{person}{Yujian Gan}, \bibinfo{person}{Xinyun Chen},
  {and} \bibinfo{person}{Matthew Purver}.} \bibinfo{year}{2021}\natexlab{a}.
\newblock \showarticletitle{Exploring Underexplored Limitations of Cross-Domain
  Text-to-{SQL} Generalization}. In \bibinfo{booktitle}{\emph{Proceedings of
  the 2021 Conference on Empirical Methods in Natural Language Processing}}.
  \bibinfo{pages}{8926--8931}.
\newblock


\bibitem[Gong and Sun(2024)]%
        {gong2024grl}
\bibfield{author}{\bibinfo{person}{Zhenzhen Gong} {and}
  \bibinfo{person}{Yongfeng Sun}.} \bibinfo{year}{2024}\natexlab{}.
\newblock \showarticletitle{Graph Reasoning Enhanced Language Models for
  Text-to-{SQL}}. In \bibinfo{booktitle}{\emph{Proceedings of the 47th
  International ACM SIGIR Conference on Research and Development in Information
  Retrieval}}. \bibinfo{pages}{2447--2451}.
\newblock


\bibitem[Guo et~al\mbox{.}(2024)]%
        {guo2024deepseekcoder}
\bibfield{author}{\bibinfo{person}{Daya Guo}, \bibinfo{person}{Qihao Zhu},
  \bibinfo{person}{Dejian Yang}, \bibinfo{person}{Zhenda Xie},
  \bibinfo{person}{Kai Dong}, \bibinfo{person}{Wentao Zhang},
  \bibinfo{person}{Guanting Chen}, \bibinfo{person}{Xiao Bi},
  \bibinfo{person}{Y. Wu}, \bibinfo{person}{Y.~K. Li}, {et~al\mbox{.}}}
  \bibinfo{year}{2024}\natexlab{}.
\newblock \showarticletitle{{DeepSeek-Coder}: When the Large Language Model
  Meets Programming -- The Rise of Code Intelligence}.
\newblock \bibinfo{journal}{\emph{arXiv preprint arXiv:2401.14196}}
  (\bibinfo{year}{2024}).
\newblock


\bibitem[Hu et~al\mbox{.}(2022)]%
        {hu2022lora}
\bibfield{author}{\bibinfo{person}{Edward~J. Hu}, \bibinfo{person}{Yelong
  Shen}, \bibinfo{person}{Phillip Wallis}, \bibinfo{person}{Zeyuan Allen-Zhu},
  \bibinfo{person}{Yuanzhi Li}, \bibinfo{person}{Shean Wang},
  \bibinfo{person}{Lu Wang}, {and} \bibinfo{person}{Weizhu Chen}.}
  \bibinfo{year}{2022}\natexlab{}.
\newblock \showarticletitle{{LoRA}: Low-Rank Adaptation of Large Language
  Models}. In \bibinfo{booktitle}{\emph{International Conference on Learning
  Representations}}.
\newblock


\bibitem[Hui et~al\mbox{.}(2024)]%
        {hui2024qwen25coder}
\bibfield{author}{\bibinfo{person}{Binyuan Hui}, \bibinfo{person}{Jian Yang},
  \bibinfo{person}{Zeyu Cui}, \bibinfo{person}{Jiaxi Yang},
  \bibinfo{person}{Dayiheng Liu}, \bibinfo{person}{Lei Zhang},
  \bibinfo{person}{Tianyu Liu}, \bibinfo{person}{Jiajun Zhang},
  \bibinfo{person}{Bowen Yu}, \bibinfo{person}{Keming Lu}, {et~al\mbox{.}}}
  \bibinfo{year}{2024}\natexlab{}.
\newblock \showarticletitle{{Qwen2.5-Coder} Technical Report}.
\newblock \bibinfo{journal}{\emph{arXiv preprint arXiv:2409.12186}}
  (\bibinfo{year}{2024}).
\newblock


\bibitem[Lee et~al\mbox{.}(2025)]%
        {lee2025dcg}
\bibfield{author}{\bibinfo{person}{Jihyung Lee}, \bibinfo{person}{Jin-Seop
  Lee}, \bibinfo{person}{Jaehoon Lee}, \bibinfo{person}{YunSeok Choi}, {and}
  \bibinfo{person}{Jee-Hyong Lee}.} \bibinfo{year}{2025}\natexlab{}.
\newblock \showarticletitle{{DCG-SQL}: Enhancing In-Context Learning for
  Text-to-{SQL} with Deep Contextual Schema Link Graph}. In
  \bibinfo{booktitle}{\emph{Proceedings of the 63rd Annual Meeting of the
  Association for Computational Linguistics (Volume 1: Long Papers)}}.
  \bibinfo{pages}{15397--15412}.
\newblock


\bibitem[Li et~al\mbox{.}(2024a)]%
        {li2024dawn}
\bibfield{author}{\bibinfo{person}{Boyan Li}, \bibinfo{person}{Yuyu Luo},
  \bibinfo{person}{Chengliang Chai}, \bibinfo{person}{Guoliang Li}, {and}
  \bibinfo{person}{Nan Tang}.} \bibinfo{year}{2024}\natexlab{a}.
\newblock \showarticletitle{The Dawn of Natural Language to {SQL}: Are We Fully
  Ready?}
\newblock \bibinfo{journal}{\emph{Proceedings of the VLDB Endowment}}
  \bibinfo{volume}{17}, \bibinfo{number}{11} (\bibinfo{year}{2024}),
  \bibinfo{pages}{3318--3331}.
\newblock


\bibitem[Li et~al\mbox{.}(2025)]%
        {li2025omnisql}
\bibfield{author}{\bibinfo{person}{Haoyang Li}, \bibinfo{person}{Shang Wu},
  \bibinfo{person}{Xiaokang Zhang}, \bibinfo{person}{Xinmei Huang},
  \bibinfo{person}{Jing Zhang}, \bibinfo{person}{Fuxin Jiang},
  \bibinfo{person}{Shuai Wang}, \bibinfo{person}{Tieying Zhang},
  \bibinfo{person}{Jianjun Chen}, \bibinfo{person}{Rui Shi}, {et~al\mbox{.}}}
  \bibinfo{year}{2025}\natexlab{}.
\newblock \showarticletitle{{OmniSQL}: Synthesizing High-Quality Text-to-{SQL}
  Data at Scale}.
\newblock \bibinfo{journal}{\emph{arXiv preprint arXiv:2503.02240}}
  (\bibinfo{year}{2025}).
\newblock


\bibitem[Li et~al\mbox{.}(2024b)]%
        {li2024codes}
\bibfield{author}{\bibinfo{person}{Haoyang Li}, \bibinfo{person}{Jing Zhang},
  \bibinfo{person}{Hanbing Liu}, \bibinfo{person}{Ju Fan},
  \bibinfo{person}{Xiaokang Zhang}, \bibinfo{person}{Jun Zhu},
  \bibinfo{person}{Renjie Wei}, \bibinfo{person}{Hongyan Pan},
  \bibinfo{person}{Cuiping Li}, {and} \bibinfo{person}{Hong Chen}.}
  \bibinfo{year}{2024}\natexlab{b}.
\newblock \showarticletitle{{CodeS}: Towards Building Open-Source Language
  Models for Text-to-{SQL}}. In \bibinfo{booktitle}{\emph{Proceedings of the
  ACM on Management of Data (SIGMOD)}}.
\newblock


\bibitem[Li et~al\mbox{.}(2023a)]%
        {li2023graphix}
\bibfield{author}{\bibinfo{person}{Jinyang Li}, \bibinfo{person}{Binyuan Hui},
  \bibinfo{person}{Reynold Cheng}, \bibinfo{person}{Bowen Qin},
  \bibinfo{person}{Chenhao Ma}, \bibinfo{person}{Nan Huo}, \bibinfo{person}{Fei
  Huang}, \bibinfo{person}{Wenyu Du}, \bibinfo{person}{Luo Si}, {and}
  \bibinfo{person}{Yongbin Li}.} \bibinfo{year}{2023}\natexlab{a}.
\newblock \showarticletitle{{Graphix-T5}: Mixing Pre-Trained Transformers with
  Graph-Aware Layers for Text-to-{SQL} Parsing}. In
  \bibinfo{booktitle}{\emph{Proceedings of the AAAI Conference on Artificial
  Intelligence}}, Vol.~\bibinfo{volume}{37}. \bibinfo{pages}{13076--13084}.
\newblock


\bibitem[Li et~al\mbox{.}(2023b)]%
        {li2023bird}
\bibfield{author}{\bibinfo{person}{Jinyang Li}, \bibinfo{person}{Binyuan Hui},
  \bibinfo{person}{Ge Qu}, \bibinfo{person}{Jiaxi Yang},
  \bibinfo{person}{Binhua Li}, \bibinfo{person}{Bowen Li},
  \bibinfo{person}{Bailin Wang}, \bibinfo{person}{Bowen Qin},
  \bibinfo{person}{Ruiying Geng}, \bibinfo{person}{Nan Huo}, {et~al\mbox{.}}}
  \bibinfo{year}{2023}\natexlab{b}.
\newblock \showarticletitle{Can {LLM} Already Serve as a Database Interface?
  {A} {BIg} Bench for Large-Scale Database Grounded Text-to-{SQLs}}. In
  \bibinfo{booktitle}{\emph{Advances in Neural Information Processing
  Systems}}, Vol.~\bibinfo{volume}{36}. \bibinfo{pages}{42330--42357}.
\newblock


\bibitem[Liu et~al\mbox{.}(2022)]%
        {liu2022issl}
\bibfield{author}{\bibinfo{person}{Aiwei Liu}, \bibinfo{person}{Xuming Hu},
  \bibinfo{person}{Li Lin}, {and} \bibinfo{person}{Lijie Wen}.}
  \bibinfo{year}{2022}\natexlab{}.
\newblock \showarticletitle{Semantic Enhanced Text-to-{SQL} Parsing via
  Iteratively Learning Schema Linking Graph}. In
  \bibinfo{booktitle}{\emph{Proceedings of the 28th ACM SIGKDD Conference on
  Knowledge Discovery and Data Mining}}. \bibinfo{pages}{1021--1030}.
\newblock


\bibitem[Liu et~al\mbox{.}(2025)]%
        {liu2025cotdpo}
\bibfield{author}{\bibinfo{person}{Hanbing Liu}, \bibinfo{person}{Haoyang Li},
  \bibinfo{person}{Xiaokang Zhang}, \bibinfo{person}{Ruotong Chen},
  \bibinfo{person}{Haiyong Xu}, \bibinfo{person}{Tian Tian},
  \bibinfo{person}{Qi Qi}, {and} \bibinfo{person}{Jing Zhang}.}
  \bibinfo{year}{2025}\natexlab{}.
\newblock \showarticletitle{Uncovering the Impact of Chain-of-Thought Reasoning
  for Direct Preference Optimization: Lessons from Text-to-{SQL}}. In
  \bibinfo{booktitle}{\emph{Proceedings of the 63rd Annual Meeting of the
  Association for Computational Linguistics (Volume 1: Long Papers)}}.
  \bibinfo{pages}{21223--21261}.
\newblock


\bibitem[Liu et~al\mbox{.}(2024)]%
        {liu2024lost}
\bibfield{author}{\bibinfo{person}{Nelson~F. Liu}, \bibinfo{person}{Kevin Lin},
  \bibinfo{person}{John Hewitt}, \bibinfo{person}{Ashwin Paranjape},
  \bibinfo{person}{Michele Bevilacqua}, \bibinfo{person}{Fabio Petroni}, {and}
  \bibinfo{person}{Percy Liang}.} \bibinfo{year}{2024}\natexlab{}.
\newblock \showarticletitle{Lost in the Middle: How Language Models Use Long
  Contexts}.
\newblock \bibinfo{journal}{\emph{Transactions of the Association for
  Computational Linguistics}}  \bibinfo{volume}{12} (\bibinfo{year}{2024}),
  \bibinfo{pages}{157--173}.
\newblock


\bibitem[Luo et~al\mbox{.}(2025)]%
        {luo2025nl2sql}
\bibfield{author}{\bibinfo{person}{Yuyu Luo}, \bibinfo{person}{Guoliang Li},
  \bibinfo{person}{Ju Fan}, \bibinfo{person}{Chengliang Chai}, {and}
  \bibinfo{person}{Nan Tang}.} \bibinfo{year}{2025}\natexlab{}.
\newblock \showarticletitle{Natural Language to {SQL}: State of the Art and
  Open Problems}.
\newblock \bibinfo{journal}{\emph{Proceedings of the VLDB Endowment}}
  \bibinfo{volume}{18}, \bibinfo{number}{12} (\bibinfo{year}{2025}).
\newblock


\bibitem[Ma et~al\mbox{.}(2025)]%
        {ma2025dbexplore}
\bibfield{author}{\bibinfo{person}{Haoyuan Ma}, \bibinfo{person}{Yongliang
  Shen}, \bibinfo{person}{Hengwei Liu}, \bibinfo{person}{Wenqi Zhang},
  \bibinfo{person}{Haolei Xu}, \bibinfo{person}{Qiuying Peng},
  \bibinfo{person}{Jun Wang}, {and} \bibinfo{person}{Weiming Lu}.}
  \bibinfo{year}{2025}\natexlab{}.
\newblock \showarticletitle{{DB-Explore}: Automated Database Exploration and
  Instruction Synthesis for Text-to-{SQL}}.
\newblock \bibinfo{journal}{\emph{arXiv preprint arXiv:2503.04959}}
  (\bibinfo{year}{2025}).
\newblock


\bibitem[Ma et~al\mbox{.}(2026)]%
        {ma2026sqlr1}
\bibfield{author}{\bibinfo{person}{Peixian Ma}, \bibinfo{person}{Xialie
  Zhuang}, \bibinfo{person}{Chengjin Xu}, \bibinfo{person}{Xuhui Jiang},
  \bibinfo{person}{Ran Chen}, {and} \bibinfo{person}{Jian Guo}.}
  \bibinfo{year}{2026}\natexlab{}.
\newblock \showarticletitle{{SQL-R1}: Training Natural Language to {SQL}
  Reasoning Model by Reinforcement Learning}. In
  \bibinfo{booktitle}{\emph{Advances in Neural Information Processing
  Systems}}, Vol.~\bibinfo{volume}{38}. \bibinfo{pages}{174505--174537}.
\newblock


\bibitem[Meng et~al\mbox{.}(2024)]%
        {meng2024simpo}
\bibfield{author}{\bibinfo{person}{Yu Meng}, \bibinfo{person}{Mengzhou Xia},
  {and} \bibinfo{person}{Danqi Chen}.} \bibinfo{year}{2024}\natexlab{}.
\newblock \showarticletitle{{SimPO}: Simple Preference Optimization with a
  Reference-Free Reward}. In \bibinfo{booktitle}{\emph{Advances in Neural
  Information Processing Systems}}, Vol.~\bibinfo{volume}{37}.
  \bibinfo{pages}{124198--124235}.
\newblock


\bibitem[{Meta AI}(2024)]%
        {meta2024llama32}
\bibfield{author}{\bibinfo{person}{{Meta AI}}.}
  \bibinfo{year}{2024}\natexlab{}.
\newblock \bibinfo{title}{Llama 3.2: Revolutionizing Edge {AI} and Vision with
  Open, Customizable Models}.
\newblock \bibinfo{howpublished}{Meta AI Blog,
  \url{https://ai.meta.com/blog/llama-3-2-connect-2024-vision-edge-mobile-devices/}}.
\newblock


\bibitem[Pourreza et~al\mbox{.}(2025a)]%
        {pourreza2025chase}
\bibfield{author}{\bibinfo{person}{Mohammadreza Pourreza},
  \bibinfo{person}{Hailong Li}, \bibinfo{person}{Ruoxi Sun},
  \bibinfo{person}{Yeounoh Chung}, \bibinfo{person}{Shayan Talaei},
  \bibinfo{person}{Gaurav~Tarlok Kakkar}, \bibinfo{person}{Yu Gan},
  \bibinfo{person}{Amin Saberi}, \bibinfo{person}{Fatma Ozcan}, {and}
  \bibinfo{person}{Sercan~O. Arik}.} \bibinfo{year}{2025}\natexlab{a}.
\newblock \showarticletitle{{CHASE-SQL}: Multi-Path Reasoning and Preference
  Optimized Candidate Selection in Text-to-{SQL}}. In
  \bibinfo{booktitle}{\emph{International Conference on Learning
  Representations}}.
\newblock


\bibitem[Pourreza and Rafiei(2023)]%
        {pourreza2023din}
\bibfield{author}{\bibinfo{person}{Mohammadreza Pourreza} {and}
  \bibinfo{person}{Davood Rafiei}.} \bibinfo{year}{2023}\natexlab{}.
\newblock \showarticletitle{{DIN-SQL}: Decomposed In-Context Learning of
  Text-to-{SQL} with Self-Correction}. In \bibinfo{booktitle}{\emph{Advances in
  Neural Information Processing Systems}}, Vol.~\bibinfo{volume}{36}.
  \bibinfo{pages}{36339--36348}.
\newblock


\bibitem[Pourreza et~al\mbox{.}(2025b)]%
        {pourreza2025reasoning}
\bibfield{author}{\bibinfo{person}{Mohammadreza Pourreza},
  \bibinfo{person}{Shayan Talaei}, \bibinfo{person}{Ruoxi Sun},
  \bibinfo{person}{Xingchen Wan}, \bibinfo{person}{Hailong Li},
  \bibinfo{person}{Azalia Mirhoseini}, \bibinfo{person}{Amin Saberi}, {and}
  \bibinfo{person}{Sercan Arik}.} \bibinfo{year}{2025}\natexlab{b}.
\newblock \showarticletitle{{Reasoning-SQL}: Reinforcement Learning with {SQL}
  Tailored Partial Rewards for Reasoning-Enhanced Text-to-{SQL}}.
\newblock \bibinfo{journal}{\emph{arXiv preprint arXiv:2503.23157}}
  (\bibinfo{year}{2025}).
\newblock


\bibitem[Qi et~al\mbox{.}(2022)]%
        {qi2022rasat}
\bibfield{author}{\bibinfo{person}{Jiexing Qi}, \bibinfo{person}{Jingyao Tang},
  \bibinfo{person}{Ziwei He}, \bibinfo{person}{Xiangpeng Wan},
  \bibinfo{person}{Yu Cheng}, \bibinfo{person}{Chenghu Zhou},
  \bibinfo{person}{Xinbing Wang}, \bibinfo{person}{Quanshi Zhang}, {and}
  \bibinfo{person}{Zhouhan Lin}.} \bibinfo{year}{2022}\natexlab{}.
\newblock \showarticletitle{{RASAT}: Integrating Relational Structures into
  Pretrained {Seq2Seq} Model for Text-to-{SQL}}. In
  \bibinfo{booktitle}{\emph{Proceedings of the 2022 Conference on Empirical
  Methods in Natural Language Processing}}. \bibinfo{pages}{3215--3229}.
\newblock


\bibitem[Qu et~al\mbox{.}(2024)]%
        {qu2024before}
\bibfield{author}{\bibinfo{person}{Ge Qu}, \bibinfo{person}{Jinyang Li},
  \bibinfo{person}{Bowen Li}, \bibinfo{person}{Bowen Qin}, \bibinfo{person}{Nan
  Huo}, \bibinfo{person}{Chenhao Ma}, {and} \bibinfo{person}{Reynold Cheng}.}
  \bibinfo{year}{2024}\natexlab{}.
\newblock \showarticletitle{Before Generation, Align it! {A} Novel and
  Effective Strategy for Mitigating Hallucinations in Text-to-{SQL}
  Generation}. In \bibinfo{booktitle}{\emph{Findings of the Association for
  Computational Linguistics: ACL 2024}}. \bibinfo{pages}{5456--5471}.
\newblock


\bibitem[Rafailov et~al\mbox{.}(2023)]%
        {rafailov2023dpo}
\bibfield{author}{\bibinfo{person}{Rafael Rafailov}, \bibinfo{person}{Archit
  Sharma}, \bibinfo{person}{Eric Mitchell}, \bibinfo{person}{Christopher~D.
  Manning}, \bibinfo{person}{Stefano Ermon}, {and} \bibinfo{person}{Chelsea
  Finn}.} \bibinfo{year}{2023}\natexlab{}.
\newblock \showarticletitle{Direct Preference Optimization: Your Language Model
  is Secretly a Reward Model}. In \bibinfo{booktitle}{\emph{Advances in Neural
  Information Processing Systems}}, Vol.~\bibinfo{volume}{36}.
\newblock


\bibitem[Raffel et~al\mbox{.}(2020)]%
        {raffel2020t5}
\bibfield{author}{\bibinfo{person}{Colin Raffel}, \bibinfo{person}{Noam
  Shazeer}, \bibinfo{person}{Adam Roberts}, \bibinfo{person}{Katherine Lee},
  \bibinfo{person}{Sharan Narang}, \bibinfo{person}{Michael Matena},
  \bibinfo{person}{Yanqi Zhou}, \bibinfo{person}{Wei Li}, {and}
  \bibinfo{person}{Peter~J. Liu}.} \bibinfo{year}{2020}\natexlab{}.
\newblock \showarticletitle{Exploring the Limits of Transfer Learning with a
  Unified Text-to-Text Transformer}.
\newblock \bibinfo{journal}{\emph{Journal of Machine Learning Research}}
  \bibinfo{volume}{21}, \bibinfo{number}{140} (\bibinfo{year}{2020}),
  \bibinfo{pages}{1--67}.
\newblock


\bibitem[Ray~Chowdhury et~al\mbox{.}(2024)]%
        {chowdhury2024rdpo}
\bibfield{author}{\bibinfo{person}{Sayak Ray~Chowdhury}, \bibinfo{person}{Anush
  Kini}, {and} \bibinfo{person}{Nagarajan Natarajan}.}
  \bibinfo{year}{2024}\natexlab{}.
\newblock \showarticletitle{Provably Robust {DPO}: Aligning Language Models
  with Noisy Feedback}. In \bibinfo{booktitle}{\emph{Proceedings of the 41st
  International Conference on Machine Learning}}
  \emph{(\bibinfo{series}{Proceedings of Machine Learning Research},
  Vol.~\bibinfo{volume}{235})}. \bibinfo{pages}{42258--42274}.
\newblock


\bibitem[Ren et~al\mbox{.}(2024)]%
        {ren2024purple}
\bibfield{author}{\bibinfo{person}{Tonghui Ren}, \bibinfo{person}{Yuankai Fan},
  \bibinfo{person}{Zhenying He}, \bibinfo{person}{Ren Huang},
  \bibinfo{person}{Jiaqi Dai}, \bibinfo{person}{Can Huang},
  \bibinfo{person}{Yinan Jing}, \bibinfo{person}{Kai Zhang},
  \bibinfo{person}{Yifan Yang}, {and} \bibinfo{person}{X.~Sean Wang}.}
  \bibinfo{year}{2024}\natexlab{}.
\newblock \showarticletitle{{PURPLE}: Making a Large Language Model a Better
  {SQL} Writer}. In \bibinfo{booktitle}{\emph{Proceedings of the 40th IEEE
  International Conference on Data Engineering}}.
\newblock


\bibitem[Ren et~al\mbox{.}(2025)]%
        {ren2025redsql}
\bibfield{author}{\bibinfo{person}{Tonghui Ren}, \bibinfo{person}{Chen Ke},
  \bibinfo{person}{Yuankai Fan}, \bibinfo{person}{Yinan Jing},
  \bibinfo{person}{Zhenying He}, \bibinfo{person}{Kai Zhang}, {and}
  \bibinfo{person}{X.~Sean Wang}.} \bibinfo{year}{2025}\natexlab{}.
\newblock \showarticletitle{The Power of Constraints in Natural Language to
  {SQL} Translation}.
\newblock \bibinfo{journal}{\emph{Proceedings of the VLDB Endowment}}
  \bibinfo{volume}{18}, \bibinfo{number}{7} (\bibinfo{year}{2025}).
\newblock


\bibitem[Scholak et~al\mbox{.}(2021)]%
        {scholak2021picard}
\bibfield{author}{\bibinfo{person}{Torsten Scholak}, \bibinfo{person}{Nathan
  Schucher}, {and} \bibinfo{person}{Dzmitry Bahdanau}.}
  \bibinfo{year}{2021}\natexlab{}.
\newblock \showarticletitle{{PICARD}: Parsing Incrementally for Constrained
  Auto-Regressive Decoding from Language Models}. In
  \bibinfo{booktitle}{\emph{Proceedings of the 2021 Conference on Empirical
  Methods in Natural Language Processing}}. \bibinfo{pages}{9895--9901}.
\newblock


\bibitem[Shao et~al\mbox{.}(2024)]%
        {shao2024deepseekmath}
\bibfield{author}{\bibinfo{person}{Zhihong Shao}, \bibinfo{person}{Peiyi Wang},
  \bibinfo{person}{Qihao Zhu}, \bibinfo{person}{Runxin Xu},
  \bibinfo{person}{Junxiao Song}, \bibinfo{person}{Xiao Bi},
  \bibinfo{person}{Haowei Zhang}, \bibinfo{person}{Mingchuan Zhang},
  \bibinfo{person}{Y.~K. Li}, \bibinfo{person}{Y. Wu}, {and}
  \bibinfo{person}{Daya Guo}.} \bibinfo{year}{2024}\natexlab{}.
\newblock \showarticletitle{{DeepSeekMath}: Pushing the Limits of Mathematical
  Reasoning in Open Language Models}.
\newblock \bibinfo{journal}{\emph{arXiv preprint arXiv:2402.03300}}
  (\bibinfo{year}{2024}).
\newblock


\bibitem[Shojaee et~al\mbox{.}(2023)]%
        {shojaee2023ppocoder}
\bibfield{author}{\bibinfo{person}{Parshin Shojaee}, \bibinfo{person}{Aneesh
  Jain}, \bibinfo{person}{Sindhu Tipirneni}, {and} \bibinfo{person}{Chandan~K.
  Reddy}.} \bibinfo{year}{2023}\natexlab{}.
\newblock \showarticletitle{Execution-based Code Generation using Deep
  Reinforcement Learning}.
\newblock \bibinfo{journal}{\emph{Transactions on Machine Learning Research}}
  (\bibinfo{year}{2023}).
\newblock


\bibitem[Sun et~al\mbox{.}(2025)]%
        {sun2025gammapo}
\bibfield{author}{\bibinfo{person}{Jie Sun}, \bibinfo{person}{Junkang Wu},
  \bibinfo{person}{Jiancan Wu}, \bibinfo{person}{Zhibo Zhu},
  \bibinfo{person}{Xingyu Lu}, \bibinfo{person}{Jun Zhou},
  \bibinfo{person}{Lintao Ma}, {and} \bibinfo{person}{Xiang Wang}.}
  \bibinfo{year}{2025}\natexlab{}.
\newblock \showarticletitle{Robust Preference Optimization via Dynamic Target
  Margins}. In \bibinfo{booktitle}{\emph{Proceedings of the 63rd Annual Meeting
  of the Association for Computational Linguistics}}.
\newblock


\bibitem[Talaei et~al\mbox{.}(2024)]%
        {talaei2024chess}
\bibfield{author}{\bibinfo{person}{Shayan Talaei},
  \bibinfo{person}{Mohammadreza Pourreza}, \bibinfo{person}{Yu-Chen Chang},
  \bibinfo{person}{Azalia Mirhoseini}, {and} \bibinfo{person}{Amin Saberi}.}
  \bibinfo{year}{2024}\natexlab{}.
\newblock \showarticletitle{{CHESS}: Contextual Harnessing for Efficient {SQL}
  Synthesis}.
\newblock \bibinfo{journal}{\emph{arXiv preprint arXiv:2405.16755}}
  (\bibinfo{year}{2024}).
\newblock


\bibitem[Ugare et~al\mbox{.}(2024)]%
        {ugare2024syncode}
\bibfield{author}{\bibinfo{person}{Shubham Ugare}, \bibinfo{person}{Tarun
  Suresh}, \bibinfo{person}{Hangoo Kang}, \bibinfo{person}{Sasa Misailovic},
  {and} \bibinfo{person}{Gagandeep Singh}.} \bibinfo{year}{2024}\natexlab{}.
\newblock \showarticletitle{{SynCode}: {LLM} Generation with Grammar
  Augmentation}.
\newblock \bibinfo{journal}{\emph{Transactions on Machine Learning Research}}
  (\bibinfo{year}{2024}).
\newblock


\bibitem[Wang et~al\mbox{.}(2025a)]%
        {wang2025macsql}
\bibfield{author}{\bibinfo{person}{Bing Wang}, \bibinfo{person}{Changyu Ren},
  \bibinfo{person}{Jian Yang}, \bibinfo{person}{Xinnian Liang},
  \bibinfo{person}{Jiaqi Bai}, \bibinfo{person}{Linzheng Chai},
  \bibinfo{person}{Zhao Yan}, \bibinfo{person}{Qian-Wen Zhang},
  \bibinfo{person}{Di Yin}, \bibinfo{person}{Xing Sun}, {and}
  \bibinfo{person}{Zhoujun Li}.} \bibinfo{year}{2025}\natexlab{a}.
\newblock \showarticletitle{{MAC-SQL}: A Multi-Agent Collaborative Framework
  for Text-to-{SQL}}. In \bibinfo{booktitle}{\emph{Proceedings of the 31st
  International Conference on Computational Linguistics}}.
  \bibinfo{pages}{540--557}.
\newblock


\bibitem[Wang et~al\mbox{.}(2020)]%
        {wang2020rat}
\bibfield{author}{\bibinfo{person}{Bailin Wang}, \bibinfo{person}{Richard
  Shin}, \bibinfo{person}{Xiaodong Liu}, \bibinfo{person}{Oleksandr Polozov},
  {and} \bibinfo{person}{Matthew Richardson}.} \bibinfo{year}{2020}\natexlab{}.
\newblock \showarticletitle{{RAT-SQL}: Relation-Aware Schema Encoding and
  Linking for Text-to-{SQL} Parsers}. In \bibinfo{booktitle}{\emph{Proceedings
  of the 58th Annual Meeting of the Association for Computational
  Linguistics}}. \bibinfo{pages}{7567--7578}.
\newblock


\bibitem[Wang et~al\mbox{.}(2025b)]%
        {wang2025ruco}
\bibfield{author}{\bibinfo{person}{Guifeng Wang}, \bibinfo{person}{Yuanfeng
  Song}, \bibinfo{person}{Meng Yang}, \bibinfo{person}{Tao Zhu},
  \bibinfo{person}{Xiaoming Yin}, {and} \bibinfo{person}{Xing Chen}.}
  \bibinfo{year}{2025}\natexlab{b}.
\newblock \showarticletitle{Beyond Query-Level Comparison: Fine-Grained
  Reinforcement Learning for Text-to-{SQL} with Automated Interpretable
  Critiques}.
\newblock \bibinfo{journal}{\emph{arXiv preprint arXiv:2511.22258}}
  (\bibinfo{year}{2025}).
\newblock


\bibitem[Wang et~al\mbox{.}(2024)]%
        {wang2024mathshepherd}
\bibfield{author}{\bibinfo{person}{Peiyi Wang}, \bibinfo{person}{Lei Li},
  \bibinfo{person}{Zhihong Shao}, \bibinfo{person}{Runxin Xu},
  \bibinfo{person}{Damai Dai}, \bibinfo{person}{Yifei Li},
  \bibinfo{person}{Deli Chen}, \bibinfo{person}{Yu Wu}, {and}
  \bibinfo{person}{Zhifang Sui}.} \bibinfo{year}{2024}\natexlab{}.
\newblock \showarticletitle{{Math-Shepherd}: Verify and Reinforce {LLMs}
  Step-by-Step without Human Annotations}. In
  \bibinfo{booktitle}{\emph{Proceedings of the 62nd Annual Meeting of the
  Association for Computational Linguistics (Volume 1: Long Papers)}}.
  \bibinfo{pages}{9426--9439}.
\newblock


\bibitem[Weng et~al\mbox{.}(2025)]%
        {weng2025graphreward}
\bibfield{author}{\bibinfo{person}{Han Weng}, \bibinfo{person}{Puzhen Wu},
  \bibinfo{person}{Longjie Cui}, \bibinfo{person}{Yi Zhan},
  \bibinfo{person}{Boyi Liu}, \bibinfo{person}{Yuanfeng Song},
  \bibinfo{person}{Dun Zeng}, \bibinfo{person}{Yingxiang Yang},
  \bibinfo{person}{Qianru Zhang}, \bibinfo{person}{Dong Huang},
  {et~al\mbox{.}}} \bibinfo{year}{2025}\natexlab{}.
\newblock \showarticletitle{{Graph-Reward-SQL}: Execution-Free Reinforcement
  Learning for Text-to-{SQL} via Graph Matching and Stepwise Reward}. In
  \bibinfo{booktitle}{\emph{Findings of the Association for Computational
  Linguistics: EMNLP 2025}}. \bibinfo{pages}{12917--12943}.
\newblock


\bibitem[Wu et~al\mbox{.}(2024)]%
        {wu2024alphadpo}
\bibfield{author}{\bibinfo{person}{Junkang Wu}, \bibinfo{person}{Xue Wang},
  \bibinfo{person}{Zhengyi Yang}, \bibinfo{person}{Jiancan Wu},
  \bibinfo{person}{Jinyang Gao}, \bibinfo{person}{Bolin Ding},
  \bibinfo{person}{Xiang Wang}, {and} \bibinfo{person}{Xiangnan He}.}
  \bibinfo{year}{2024}\natexlab{}.
\newblock \showarticletitle{{AlphaDPO}: Adaptive Reward Margin for Direct
  Preference Optimization}.
\newblock \bibinfo{journal}{\emph{arXiv preprint arXiv:2410.10148}}
  (\bibinfo{year}{2024}).
\newblock


\bibitem[Yang et~al\mbox{.}(2024)]%
        {yang2024mbrdpo}
\bibfield{author}{\bibinfo{person}{Guangyu Yang}, \bibinfo{person}{Jinghong
  Chen}, \bibinfo{person}{Weizhe Lin}, {and} \bibinfo{person}{Bill Byrne}.}
  \bibinfo{year}{2024}\natexlab{}.
\newblock \showarticletitle{Direct Preference Optimization for Neural Machine
  Translation with Minimum {Bayes} Risk Decoding}. In
  \bibinfo{booktitle}{\emph{Proceedings of the 2024 Conference of the North
  American Chapter of the Association for Computational Linguistics: Human
  Language Technologies (Volume 2: Short Papers)}}.
\newblock


\bibitem[Yao et~al\mbox{.}(2025)]%
        {yao2025arctic}
\bibfield{author}{\bibinfo{person}{Zhewei Yao}, \bibinfo{person}{Guoheng Sun},
  \bibinfo{person}{Lukasz Borchmann}, \bibinfo{person}{Gaurav Nuti},
  \bibinfo{person}{Zheyu Shen}, \bibinfo{person}{Minghang Deng},
  \bibinfo{person}{Bohan Zhai}, \bibinfo{person}{Hao Zhang},
  \bibinfo{person}{Ang Li}, {and} \bibinfo{person}{Yuxiong He}.}
  \bibinfo{year}{2025}\natexlab{}.
\newblock \showarticletitle{{Arctic-Text2SQL-R1}: Simple Rewards, Strong
  Reasoning in Text-to-{SQL}}.
\newblock \bibinfo{journal}{\emph{arXiv preprint arXiv:2505.20315}}
  (\bibinfo{year}{2025}).
\newblock


\bibitem[Yu et~al\mbox{.}(2018)]%
        {yu2018spider}
\bibfield{author}{\bibinfo{person}{Tao Yu}, \bibinfo{person}{Rui Zhang},
  \bibinfo{person}{Kai Yang}, \bibinfo{person}{Michihiro Yasunaga},
  \bibinfo{person}{Dongxu Wang}, \bibinfo{person}{Zifan Li},
  \bibinfo{person}{James Ma}, \bibinfo{person}{Irene Li},
  \bibinfo{person}{Qingning Yao}, \bibinfo{person}{Shanelle Roman},
  {et~al\mbox{.}}} \bibinfo{year}{2018}\natexlab{}.
\newblock \showarticletitle{Spider: A Large-Scale Human-Labeled Dataset for
  Complex and Cross-Domain Semantic Parsing and Text-to-{SQL} Task}. In
  \bibinfo{booktitle}{\emph{Proceedings of the 2018 Conference on Empirical
  Methods in Natural Language Processing}}. \bibinfo{pages}{3911--3921}.
\newblock


\bibitem[Zhai et~al\mbox{.}(2025)]%
        {zhai2025excot}
\bibfield{author}{\bibinfo{person}{Bohan Zhai}, \bibinfo{person}{Canwen Xu},
  \bibinfo{person}{Yuxiong He}, {and} \bibinfo{person}{Zhewei Yao}.}
  \bibinfo{year}{2025}\natexlab{}.
\newblock \showarticletitle{Optimizing Reasoning for Text-to-{SQL} with
  Execution Feedback}. In \bibinfo{booktitle}{\emph{Findings of the Association
  for Computational Linguistics: ACL 2025}}.
\newblock


\bibitem[Zhang and Shasha(1989)]%
        {zhang1989ted}
\bibfield{author}{\bibinfo{person}{Kaizhong Zhang} {and}
  \bibinfo{person}{Dennis Shasha}.} \bibinfo{year}{1989}\natexlab{}.
\newblock \showarticletitle{Simple Fast Algorithms for the Editing Distance
  between Trees and Related Problems}.
\newblock \bibinfo{journal}{\emph{SIAM J. Comput.}} \bibinfo{volume}{18},
  \bibinfo{number}{6} (\bibinfo{year}{1989}), \bibinfo{pages}{1245--1262}.
\newblock


\bibitem[Zhang et~al\mbox{.}(2025)]%
        {zhang2025rewardsql}
\bibfield{author}{\bibinfo{person}{Yuxin Zhang}, \bibinfo{person}{Meihao Fan},
  \bibinfo{person}{Ju Fan}, \bibinfo{person}{Mingyang Yi},
  \bibinfo{person}{Yuyu Luo}, \bibinfo{person}{Jian Tan}, {and}
  \bibinfo{person}{Guoliang Li}.} \bibinfo{year}{2025}\natexlab{}.
\newblock \showarticletitle{{Reward-SQL}: Boosting Text-to-{SQL} via Stepwise
  Reasoning and Process-Supervised Rewards}.
\newblock \bibinfo{journal}{\emph{arXiv preprint arXiv:2505.04671}}
  (\bibinfo{year}{2025}).
\newblock


\bibitem[Zhong et~al\mbox{.}(2020)]%
        {zhong2020testsuite}
\bibfield{author}{\bibinfo{person}{Ruiqi Zhong}, \bibinfo{person}{Tao Yu},
  {and} \bibinfo{person}{Dan Klein}.} \bibinfo{year}{2020}\natexlab{}.
\newblock \showarticletitle{Semantic Evaluation for Text-to-{SQL} with
  Distilled Test Suites}. In \bibinfo{booktitle}{\emph{Proceedings of the 2020
  Conference on Empirical Methods in Natural Language Processing}}.
  \bibinfo{pages}{396--411}.
\newblock


\end{thebibliography}

\end{document}